\documentclass[review]{elsarticle}

\usepackage{lineno,hyperref}
\modulolinenumbers[5]

\usepackage[nolist]{acronym}
\begin{acronym}
\acro{fnn}[FNN]{Feed-Forward Neural Network}
\acro{nsgaiii}[NSGA-III]{Non-dominated Sorting Genetic Algorithm III}
\end{acronym}    
\usepackage{amsmath,amsthm,amssymb,epsfig,bm}
\usepackage{longtable}
\usepackage{array}
\usepackage{float}

\usepackage{xcolor} 
\usepackage{soul}   
\usepackage{framed}
\usepackage{graphicx}
\usepackage{cleveref}
\usepackage{float}
\usepackage{footnote}
\usepackage{comment}
\usepackage{subcaption}
\usepackage[yyyymmdd]{datetime}
\usepackage{booktabs,caption}
\usepackage[]{hyperref}
\usepackage{orcidlink}
\usepackage{enumitem}
\hypersetup{
 colorlinks  = true, 
 urlcolor   = blue, 
 linkcolor  = black, 
 citecolor  = blue 
}
\usepackage[utf8]{inputenc}
 
\usepackage{listings}
\usepackage{color}
\definecolor{codegreen}{rgb}{0,0.6,0}
\definecolor{codegray}{rgb}{0.5,0.5,0.5}
\definecolor{codepurple}{rgb}{0.58,0,0.82}
\definecolor{backcolour}{rgb}{0.95,0.95,0.92}
\lstdefinestyle{mystyle}{
  backgroundcolor=\color{backcolour},  
  commentstyle=\color{codegreen},
  keywordstyle=\color{magenta},
  numberstyle=\tiny\color{codegray},
  stringstyle=\color{codepurple},
  basicstyle=\footnotesize,
  breakatwhitespace=false,     
  breaklines=true,         
  captionpos=b,          
  keepspaces=true,         
  numbers=left,          
  numbersep=5pt,         
  showspaces=false,        
  showstringspaces=false,
  showtabs=false,         
  tabsize=2,
  escapeinside={<@}{@>},
}
 
\usepackage{booktabs} 

\usepackage{soul} 
\soulregister\cite7
\soulregister\ref7
\soulregister\pageref7
\usepackage{bm}

\usepackage{nomencl} 
\usepackage{tikz}
\makenomenclature

\usepackage{multicol}

\journal{To Be Determined}

\makeatletter
\AtBeginDocument{\let\hl\@firstofone}
\makeatother

\begin{document}

\begin{frontmatter}

\title{\large Learning While Searching: Optimizer-Agnostic Online Surrogates for Expensive Multi-Objective Optimization}


\author{Omer F. Erdem$^{a*}$ \orcidlink{0000-0002-2931-3591}, Majdi I. Radaideh$^{a,b*}$ \orcidlink{0000-0002-2743-0567}}

\cortext[mycorrespondingauthor]{Corresponding Author: M. I. Radaideh (radaideh@umich.edu), Omer F. Erdem (oferdem@umich.edu)}

\address{$^{a}$Department of Nuclear Engineering and Radiological Sciences, University of Michigan, Ann Arbor, MI 48109, United States}

\address{$^{b}$Department of Electrical Engineering and Computer Science, Computer Science and Engineering Division, University of Michigan, Ann Arbor, MI 48109, United States}

\small

\begin{abstract}
Population-based optimizers can trace Pareto fronts of engineering designs without gradients, but they typically require thousands of fitness evaluations, prohibitive when each is a high-fidelity simulation. We propose the Optimization Framework with Guiding Surrogates (OFGS), an online surrogate-assisted framework compatible with any population-based optimizer without modifying its operators. OFGS trains a neural-network surrogate fully online without pre-training and evaluates part of the population at every generation to stay anchored to the true objective. True evaluations are partitioned into six data sets for training, validation, and error estimation; automatic input and output transformations let the surrogate train on small datasets; and a two-way trust rule based on local and global surrogate errors sets the fraction of true evaluations per generation and selects the individuals receiving them. OFGS was tested with NSGA-III on 12 DTLZ and ZDT problems, with moth-flame optimization on 43 single-objective functions including CEC2017, and on constrained single- and multi-objective welded beam problems, over 20 independent runs. On the multi-objective benchmarks, OFGS reduced true evaluations by 22--87\% (median 78\%) with at most 0.6\% hypervolume loss. On the welded beam problems, it used 87\% and 83\% fewer true evaluations, staying within 0.5\% of the base optimizers' solutions. On the single-objective functions, it reduced evaluations on 34 of 43 but reached a worse final value on 13, mostly steep and hybrid ones. OFGS substantially reduces the cost of expensive multi-objective optimization with nearly unchanged solution quality, and suits single-objective problems whose objective does not change steeply across the search space.
\end{abstract}

\begin{keyword}
\small
Surrogate-assisted Optimization, Evolutionary Algorithms, Neural Networks, Model Trust, Constraint Handling
\end{keyword}

\end{frontmatter}

\section{Introduction}
\label{sec:intro}

Engineering designs such as a nuclear reactor core~\cite{radaideh2021physics, radaideh2025multistep}, an aircraft wing, or a heat exchanger must be economical, safe, and physically feasible at once, and improving one of these goals usually harms another~\cite{erdem2025multi}. The optimizer must therefore find the \textbf{Pareto front}, the set of designs where no objective can be improved without worsening another~\cite{deng_evolutionary_2025, price2022multiobjective}. Because each design is typically evaluated with a high-fidelity simulation that provides no closed-form expression or gradients, \textbf{evolutionary algorithms} are well suited to these problems and can trace a Pareto front in a single run~\cite{jin_surrogate-assisted_2011}. However, they often require thousands of evaluations, which becomes prohibitive when each simulation takes minutes to hours~\cite{radaideh2021large, gu2023openneomc}.

Surrogate models reduce this cost by replacing the simulation with a cheap approximation for part of the population~\cite{lim_generalizing_2010}. A surrogate trained offline on randomly sampled designs can lead the optimizer to optima that exist only in the surrogate. Training online on the designs the optimizer visits avoids this, but the training data then shift and concentrate as the population converges, and models trained under a fixed-distribution assumption generalize poorly~\cite{palotai_online_2025}. The surrogate must therefore be managed together with the optimization, deciding how far to trust it and which true evaluations it can replace. Existing online surrogate-assisted methods were largely developed for budgets of a few hundred evaluations~\cite{chugh_survey_2019} and become costly as the archive grows, limiting their use in many-objective problems. We propose the \textbf{Optimization Framework with Guiding Surrogates (OFGS)}, which trains and manages the surrogate entirely online without pre-training and evaluates the true fitness function at every generation, keeping the search anchored to the true objective from the first generation to convergence. OFGS can be coupled with any population-based optimizer without modifying its operators and reduces the number of true fitness evaluations required by the optimization.


\begin{table*}[!t]  

\small

\begin{framed}
\setlength{\nomitemsep}{-6pt}
\begin{multicols}{2}
\nomenclature{EA}{Evolutionary Algorithm}
\nomenclature{CSEA}{Classification-based SAEA}
\nomenclature{GP}{Gaussian Process}
\nomenclature{K-RVEA}{Kriging-assisted Reference Vector Guided EA}
\nomenclature{MFO}{Moth-flame Optimization}
\nomenclature{NN}{Neural Network}
\nomenclature{NSGA-III}{Non-dominated Sorting Genetic Algorithm III}
\nomenclature{ParEGO}{Pareto Efficient Global Optimization}
\nomenclature{SAEA}{Surrogate Assisted Evolutionary Algorithm}
\nomenclature{OFGS}{Optimization Framework with Guiding Surrogates}

\printnomenclature

\end{multicols}
\end{framed}

\end{table*}

\subsection{Literature Review}
\label{sec:background}


Evolutionary algorithms are widely used for the global optimization of multimodal engineering design problems, but they typically require thousands of function evaluations, which becomes prohibitive when each evaluation involves a high-fidelity simulation costing minutes to hours \cite{ong_surrogate-assisted_2005}. \textbf{Surrogate-assisted evolutionary algorithms (SAEAs)} reduce this cost by approximating the fitness function with computationally efficient models \cite{jin_surrogate-assisted_2011, radaideh2020analyzing, radaideh2022model}. Because surrogate errors make the fitness seen by the optimizer uncertain \cite{jin_evolutionary_2005}, model management, which determines when and for which individuals the true fitness function is evaluated, is central to reliable search \cite{jin_surrogate-assisted_2011, jin_data-driven_2019}. Gaussian processes (GP) and radial basis function models are the most widely used surrogates in SAEAs \cite{liu_behavioral_2025}; GPs provide uncertainty estimates but scale poorly with the number of samples \cite{radaideh2020surrogate}, whereas neural networks are accurate and flexible but require large amounts of training data \cite{sturek_surrogate_2025, radaideh2019combining, myers2025pymaise}. Recent reviews cover global-local hybrids, ensembles, and infill criteria in detail \cite{du_review_2026, wang_review_2026}.


For \textbf{expensive multi- and many-objective problems}, ParEGO \cite{knowles_parego_2006} fits a single GP to randomly weighted augmented Tchebycheff scalarizations, so the model represents one scalarized objective at a time and retains no information about the overall Pareto front. K-RVEA \cite{chugh_surrogate-assisted_2018} builds one Kriging model per objective and uses reference vectors to balance convergence and diversity, while Kriging's predictive uncertainty is commonly exploited in infill criteria to balance exploration and exploitation \cite{picheny_benchmark_2013}. However, Kriging training scales cubically with the number of samples; a cost repeated at every generation for each objective. Incremental learning reduces this cost to quadratic complexity \cite{yin_fast_2023}, which still grows faster than linearly with the archive. CSEA \cite{pan_classification-based_2019} avoids approximating the objectives by classifying candidates as dominated or not relative to a set of reference solutions, but it yields only dominance labels and its accuracy depends on the selected references. These methods were primarily developed and benchmarked for budgets of a few hundred evaluations \cite{knowles_parego_2006, wang_adaptive_2020}.


\textbf{Online surrogate training} has also been adopted in molecular dynamics \cite{jinnouchi_--fly_2019, tynes_will_2026}, multiscale finite element analysis \cite{rocha_--fly_2021, fritzen_--fly_2019}, and digital twins \cite{palotai_online_2025, palotai_online_2026, nabila2026physics}, where offline-trained surrogates lose reliability as operating conditions evolve \cite{palotai_online_2026} and online training on solver-generated data improves generalization \cite{meyer_training_2023}. Within optimizers, neural network (NN) and other machine learning surrogates have been retrained online in particle swarm optimization \cite{cai_online_2020, hu_dynamic_2025}, thermal layout optimization \cite{zhao_online_2024}, nanocluster structure search \cite{wang_accelerated_2022}, and evolutionary neural architecture search \cite{xue_effective_2024, xue_surrogate_2025, xue_graph_2025, greenwood_surrogate-assisted_2022}, while in well control optimization, older samples are discarded at each iteration to preserve local accuracy \cite{yu_active_2022}. In these works, the surrogate either approximates a system or simulation component, or is \textbf{tailored to a specific application} or solution representation, rather than serving as a general component of an optimizer whose data distribution is driven by the search itself.


\textbf{The approach closest to the present work} builds a NN surrogate from the initial population without prior training data, evaluates all individuals with the surrogate, and reevaluates every nondominated individual with high-fidelity computations \cite{sato_fast_2022}. The surrogate error is not assessed, so the number of true evaluations per generation is set by the size of the nondominated set rather than by the accuracy of the surrogate. Moreover, reevaluating only the nondominated individuals corrects overestimated predictions but leaves underestimated regions without true evaluations \cite{jones2001taxonomy}. \textbf{Existing approaches are therefore limited} to small evaluation budgets, restricted to local accuracy, tailored to a specific application or solution representation, or select individuals for true evaluation deterministically without adapting the number of evaluations to the surrogate error. The present framework targets expensive many-objective problems with ten or more decision variables and five or more objectives that require many evaluations. It trains regression NNs fully online and adjusts the number of true evaluations according to separately measured local and global trust in the surrogate. Individuals are selected for true evaluation stochastically by ranked performance, so that underestimated regions retain a probability of being evaluated, and candidates predicted to violate constraints are filtered before true evaluation.

\subsection{Novelty}
\label{sec:novelty}

The main contributions of OFGS are as follows:
\begin{itemize}
\item \textbf{Fully online, optimizer-independent surrogate management:} The surrogate is trained and managed entirely during the optimization, without pre-training, on data collected along the optimization trajectory, so it is trained densely in the regions the optimizer explores and can learn Pareto fronts in narrow regions of the design space that offline surrogates built from random samples may miss. OFGS replaces only the fitness function call and can be coupled with any population-based optimizer without modifying its operators. The true fitness function is evaluated at every generation, designs identical to previously evaluated ones reuse their stored values, and the reported Pareto front consists only of truly evaluated designs.
\item \textbf{A network that adapts its representation to the problem:} A trainable input layer applies warp \cite{kumaraswamy_generalized_1980, snoek_input_2014}, Gaussian peak, and sigmoid transformations alongside the identity, so the network can represent rapidly varying, narrow-peaked, and step-like responses that standard feedforward networks approximate poorly. Sinusoidal input features are added during the run when a periodogram test detects periodic dependence, and objectives and constraints spanning several orders of magnitude are modeled through a signed logarithmic transformation fitted to the initial data.
\item \textbf{Trust-controlled allocation of true evaluations:} A single surrogate captures both global and local behavior; its global and local accuracy are measured separately, and the number of true evaluations is increased or decreased according to both. Individuals are ranked by the CNR score \cite{erdem2026maeo}, which avoids constructing the full Pareto front at each generation, and true evaluations concentrate on the top-ranked individuals to correct overestimated predictions while lower-ranked ones keep a probability of evaluation to correct underestimated ones. Distance-based adaptive sampling keeps the model learning across the whole design space, and built-in constraint handling either redirects the evaluation budget to predicted-feasible individuals or penalizes predicted-infeasible ones, so fewer simulations are spent on infeasible designs.
\end{itemize}
Combined, these components reduce the number of true fitness evaluations by up to 87\% and improve convergence on the test problems where the surrogate trained successfully, as we will explore and demonstrate later in Section~\ref{sec:results}.

\section{Proposed Framework}
\label{sec:framework}



In simplest terms, the proposed method works by replacing the fitness function evaluations of an optimizer with predicted individuals instead of expensive simulations. All the subroutines described in this section are implemented to either make the training and prediction processes stable, to help the surrogate model train in less generations, or to make the optimizer receive data with least amount of disruption due to surrogate predictions. Although the surrogate can be any trainable model, this study focuses on neural networks.

\begin{figure}
    \centering
    \includegraphics[width=1\linewidth]{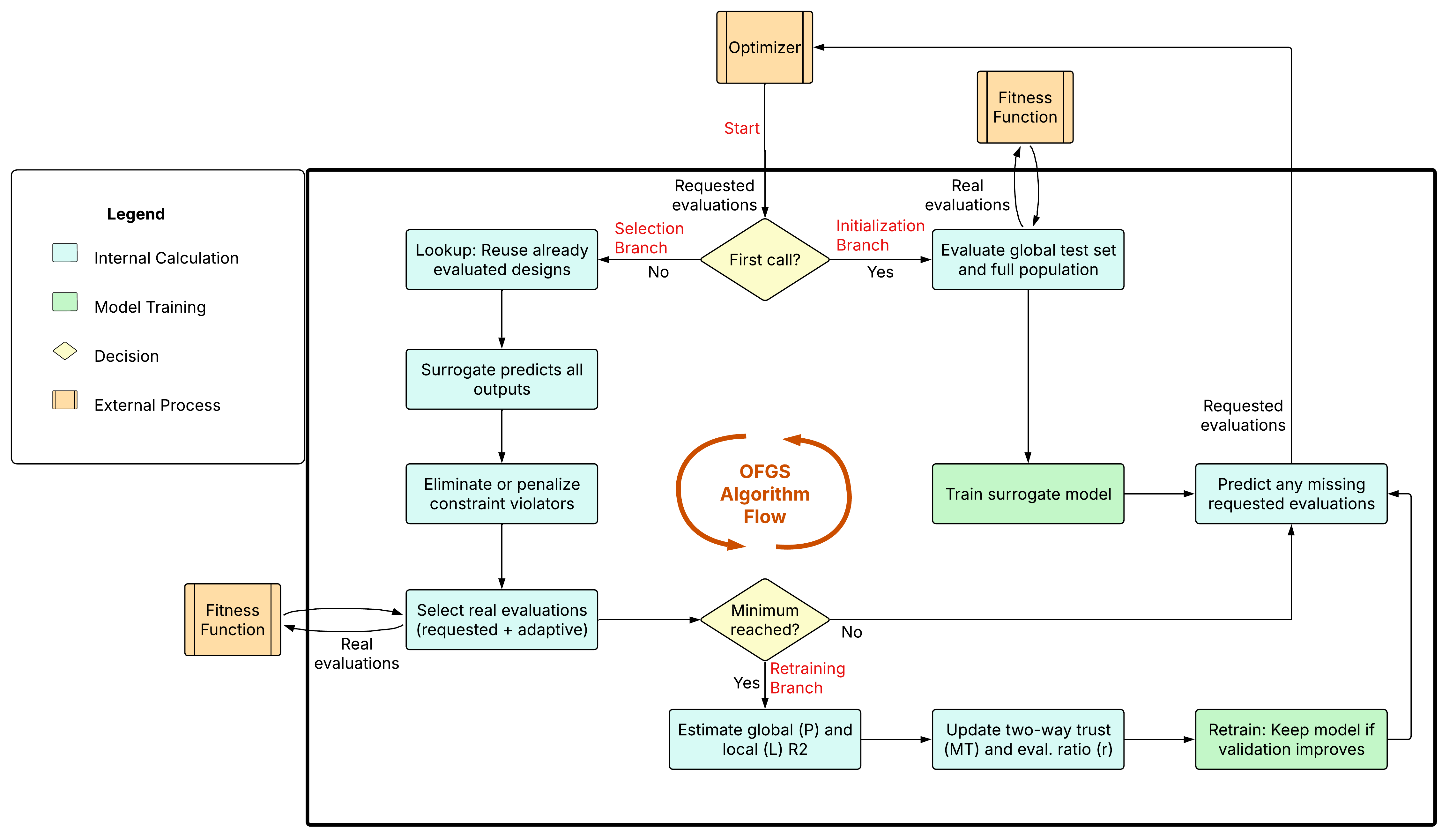}
    \caption{Flow diagram of the OFGS algorithm.}
    \label{fig:OFGS_flow}
\end{figure}

Since the fitness function is replaced with a surrogate model instead of the inner structure of the optimizer, any optimization algorithm that sends its current population in a single batch can be used with the proposed algorithm. The efficiency of OFGS is expected to vary depending on the choice of the underlying optimizer. The main elements of the OFGS algorithm are summarized in the flowchart shown in Figure \ref{fig:OFGS_flow}.

\subsection{Initialization}

OFGS is initialized by evaluating a permanent test set, and the entire initial generation of the optimizer. The hypervolume (HV)~\cite{zitzler_multiobjective_1999} reference point is set to the nadir point of the initial generation. The permanent test set and initial generation of the optimizer creates the only additional fitness function evaluations of OFGS. The user can also request a warm start to start replacing individuals from the first generation instead of using it as the initial training data, increasing the initial overhead but possibly decreasing the number of future evaluations per generation due to increased model trust. 

NNs are selected as the base model since high dimensional optimization requires thousands of evaluations, memory and training time requirements of Kriging and RBF interpolation methods make these methods unavailable. Comparing the continual learning strategies in a previous work, implementing a full retraining at every cycle is selected as the continual learning strategy for the NN model \cite{erdem_evaluating_2027}. 


\subsection{Input Transformations}

The surrogate network is preceded by an input transformation layer that acts on each of the $d$ design variables separately. Each variable $x_i$, scaled to $[0,1]$ by its bounds, is connected to four units whose outputs depend on $x_i$ alone: an identity unit $x_i$; a monotone warp $1-(1-x_i^{a_i})^{b_i}$; a smooth step $\sigma\!\left((x_i-c_i)/\tau_i\right)$; and a peak $\exp\!\left(-((x_i-\mu_i)/s_i)^2\right)$. The parameters $a_i$, $b_i$, $c_i$, $\tau_i$, $\mu_i$ and $s_i$ are trained jointly with the network, and the resulting $4d$ features feed fully connected hidden layers that are otherwise unchanged. 

A multilayer perceptron with smooth activations learns smooth, monotone, and low-frequency dependence accurately~\cite{rahaman_spectral_2019}, but three forms require either very large weights or dense data near the feature, neither of which is available from a few thousand samples: steep or singular behavior at a bound, as in power laws; sharp transitions at an unknown location; and localized peaks. The warp addresses the first. Learned monotone warping of individual inputs was introduced for Gaussian-process surrogates through the Beta distribution function \cite{snoek_input_2014}; we use the closely related Kumaraswamy distribution \cite{kumaraswamy_generalized_1980, jones_kumaraswamys_2009}, whose closed-form distribution function is inexpensive to evaluate and differentiate inside a network. The warp reduces to the identity for $a_i=b_i=1$ and steepens toward the lower bound for $a_i<1$ and toward the upper bound for $b_i<1$. Because the warp couples the position and the sharpness of a transition, it cannot represent a sharp step in the interior of the range; the sigmoid and Gaussian units therefore provide an explicit location and a logarithmically parameterized width that can shrink rapidly during training. All trainable units are initialized as wide, nearly neutral functions, and the identity unit keeps the untransformed input available, so problems that require none of these forms are not affected.

Building a network from a library of elementary functions follows the Equation Learner (EQL) \cite{martius_extrapolation_2016, sahoo_learning_2018}, whose units include the identity, sinusoids, multiplication, and division, and whose sparsity-regularized combinations yield closed-form expressions that extrapolate. OFGS departs from EQL in two respects that follow from the purpose of a surrogate within a bounded design space. First, the surrogate is evaluated only inside the variable bounds, so extrapolation is not required. Second, the responses of interest couple their inputs multiplicatively, which a sparse linear combination of single-input features cannot represent, so a fully connected network is retained after the transformation layer. Sinusoidal units are not trained in the same way as the other units: a trainable sine unit only converges to an oscillation frequency it is initialized close to, so OFGS determines the frequencies from the data instead and adds the corresponding units to the layer during the run (Section~\ref{sec:periodogram}).

\subsubsection{Sinusoidal Relation Detection}
\label{sec:periodogram}

Periodic dependence on individual design variables is common in engineering problems, for example through angles, phases, or spatial periods. A network with smooth activation functions represents such dependence poorly: it fits the low-frequency trend and leaves the oscillation as error \cite{sitzmann_implicit_2020}. Adding sinusoidal neurons does not solve this on its own, because their frequency cannot be learned by gradient descent. The loss as a function of the frequency $k$ of a unit $\sin(2\pi k x_i)$ is itself oscillatory, so its gradient carries useful information only close to the true frequency. \textbf{OFGS therefore estimates frequencies outside the network with a least-squares periodogram} \cite{lomb_least-squares_1976, scargle_studies_1982} and adds sinusoidal features with fixed frequencies~\cite{tancik_fourier_2020}.

At every retraining, a sample of at most 4{,}000 training points is detrended by subtracting the out-of-fold predictions of a quadratic ridge model, which also includes the sinusoidal features already accepted. For each input $x_i$ and output $y_j$, the power $P_{ij}(k)$ is the share of residual variance explained by a fit of $\alpha\sin(2\pi k x_i)+\beta\cos(2\pi k x_i)$, evaluated for $k$ from 4 to 32 periods over the variable bounds and refined around the peak. The detection threshold is the 95th percentile of the maximum power over 100 permutations of the residuals, so pure noise triggers a detection with 5\% probability. A candidate is accepted only if it is detected at two consecutive checks and if adding it reduces the out-of-fold ridge error by at least 15\%. An accepted frequency adds the pair $\sin(2\pi k x_i)$ and $\cos(2\pi k x_i)$ to the transformation layer, with at most two pairs per input. Their weights into the first hidden layer start at zero, so adding them does not change the current predictions, and an unhelpful pair keeps small weights and leaves the smooth model unaffected.

A neural network with a single hidden layer can approximate any continuous function to arbitrary accuracy, given a sufficient number of neurons \cite{hornik_multilayer_1989}. In practice, however, this theoretical capacity is limited by the available training data and computational time; the present optimization task provides limited data and requires the surrogate to train quickly. The input transformation layer addresses this limitation by embedding known solution patterns that the model is likely to encounter. Rather than performing a free-form regression over the entire problem, the network fits these known patterns in its initial layer, without reducing prediction performance.

\subsection{Output Transformations}

When an output distribution has long tails, as for objectives that span several orders of magnitude, the network spends its capacity on the few extreme values. Neurons are driven to large activations to reach the tails, the squared-error loss is dominated by them, and differences among the bulk of the samples become too small to resolve. Standard scaling does not help because it is linear: it shifts and rescales the distribution but leaves its shape, and therefore the tails, unchanged. OFGS therefore applies a nonlinear transformation to every output before standardization~\cite{yeo_new_2000}.

\begin{figure}[H]
\centering
\includegraphics[width=0.75\linewidth]{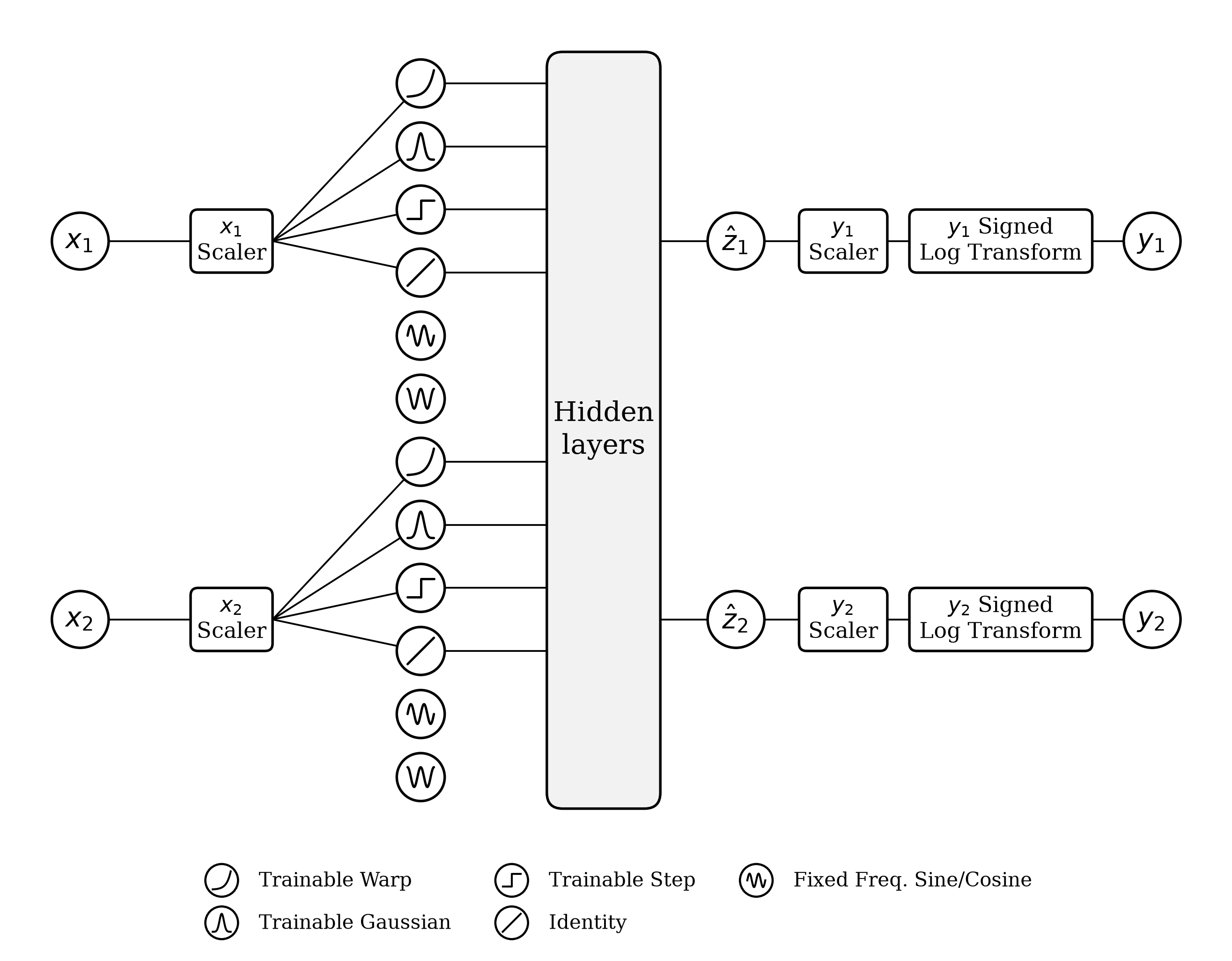}
\caption{Input and output transformation layers of OFGS.}
\label{fig:fig2_transform}
\end{figure}

Each output $y_j$ is transformed by the signed logarithm:
\begin{equation}
  \hat{z}_j = \operatorname{sign}(u)\,\log_{10}\!\left(1+\frac{|u|}{s_j}\right), \qquad u = y_j - c_j ,
\end{equation}
with center $c_j=0$ by default. The scale $s_j$ is chosen so that the ratio of the range to the interquartile range of the transformed initial data is as close as possible to 2, the value for a uniform distribution. Data that are already close to uniform therefore receive a large $s_j$ and a nearly linear transformation, while data with long tails receive a small $s_j$ and a strong compression. The tails are compressed toward the bulk and the dense regions are expanded. The transformed outputs are then standardized to keep the range of the output neurons small. Center and scale are fitted once on the initial data and kept fixed for the whole run, since changing them would change the meaning of the trained network's outputs, and predictions are transformed back to original units before they are used by the optimizer. Because the transformation is set from the initial data alone, an output that looks nearly normal there but descends many orders of magnitude during the search gains no additional resolution near the optimum (see Section~\ref{sec:limitations}). The input and output transformation layers of OFGS are illustrated in Figure \ref{fig:fig2_transform}.

\subsection{Data Management}
\label{sec:data_management}


Each real evaluation is either used for \textbf{training, validation or testing}, and every point that is no longer needed for an unbiased estimate is moved into the training data, so no evaluation is wasted. The datasets described in Table~\ref{tab:data_sets} are disjoint at all times.

\begin{table}[htbp]
\centering
\caption{Data sets of the surrogate model.}
\label{tab:data_sets}
\begin{tabular}{lll}
\hline
Set & Content & Role \\
\hline
$\mathcal{T}$ & Training pool & Training \\
$\mathcal{P}$ & Permanent test set, sampled once & Global error metric; never trained \\
$\mathcal{V}_0$ & Fixed share of the initial training data & Global training validation; never trained \\
$\mathcal{L}$ & Recent optimization points, not yet trained on & Local error \\
$\mathcal{V}_L$ & Share of the released (oldest) generation & Local validation, then training \\
$\mathcal{V}_A$ & Adaptive points of the retraining generation & Global validation expansion, then training \\
\hline
\end{tabular}
\end{table}

Optimization points evaluated in a generation join the local test set $\mathcal{L}$, and adaptive points (Section~\ref{sec:selection}) form the validation set $\mathcal{V}_A$.

A fixed share of the evaluation budget is assigned to adaptive sampling. Random candidates are drawn across the design space, and those farthest from the current training data are evaluated as the adaptive points of the generation, forming $\mathcal{V}_A$. Because these points are selected by distance alone, independently of predicted performance and constraints, they keep the surrogate learning across the whole design space, including infeasible regions.

The model is retrained on $\mathcal{T}$ with early stopping on $\mathcal{V}_0 \cup \mathcal{V}_L \cup \mathcal{V}_A$, and the retrained model replaces the current model only if it reaches a lower error on this validation set than the current model, so retraining cannot degrade the surrogate. $\mathcal{V}_L$ and $\mathcal{V}_A$ then join $\mathcal{T}$. Splitting the released generation lets both training and validation follow the moving Pareto front immediately. In the limit where a single generation reaches the minimum number of individuals required for retraining, $\mathcal{L}$ contains only the current generation, which is tested and then split between $\mathcal{V}_L$ and $\mathcal{T}$ in the same generation.

The two test sets do not cause leakage: $\mathcal{P}$ is never trained on, so the global error is always out of sample, and each point of $\mathcal{L}$ is tested by a model that has not seen it before it is released into training. Only $\mathcal{P}$ and $\mathcal{V}_0$, evaluated at initialization, never reach the training data. $\mathcal{L}$ thus serves only the local error, while $\mathcal{V}_L$ and $\mathcal{V}_A$ serve only the validation of the training: a share of the generation released from $\mathcal{L}$ forms $\mathcal{V}_L$ and the rest enters $\mathcal{T}$ directly, and both $\mathcal{V}_L$ and $\mathcal{V}_A$ join $\mathcal{T}$ right after the training they validate.

\subsection{Selection of Real Evaluations}
\label{sec:selection}

In each generation, a share of the population is evaluated with the true fitness function. The share of real evaluations ($r$) will be defined in Eq.~\eqref{eq:eval_ratio} in the appropriate context after the model error and model trust are explained. 

By default, 80\% of these evaluations are allocated by rank-based sampling and 20\% by adaptive sampling. For rank-based sampling, each predicted objective value is first clipped at the best value of that objective observed so far among the true evaluations, so the surrogate cannot rank a candidate better than the best solution actually evaluated. Individuals are then ranked on the clipped predictions, using the composite performance score $\text{CNR}_m$ \cite{erdem2026maeo} (Crowding-Nadir-Rank), which reduces to the clipped fitness itself when there is a single objective:
\begin{equation}
    \text{CNR}_m = \left( 1 - \frac{\mathrm{rank}_m}{\max(\mathrm{rank}_n)} \right) + \frac{\mathrm{CD}_m + \mathrm{RD}_m}{2\left(\max(\mathrm{rank}_n) + 1\right)},
    \qquad
    n \in \{1, \dots, N\}
    \label{eq:indiv_score}
\end{equation}
where $N$ is the size of the population, $\mathrm{rank}_m$ is the Pareto rank of individual $x$ (lower is better), $\mathrm{CD}_m \in [0,1]$ is its normalized crowding distance in the same rank, and $\mathrm{RD}_m \in [0,1]$ is its min-max reference normalized distance from the nadir point defined at initialization. Because the second term is always smaller than the gap between consecutive rank terms, individuals of different Pareto ranks remain strictly separated, and the score is computed without constructing the full Pareto front.

\begin{figure}[H]
\centering
\includegraphics[width=1\linewidth]{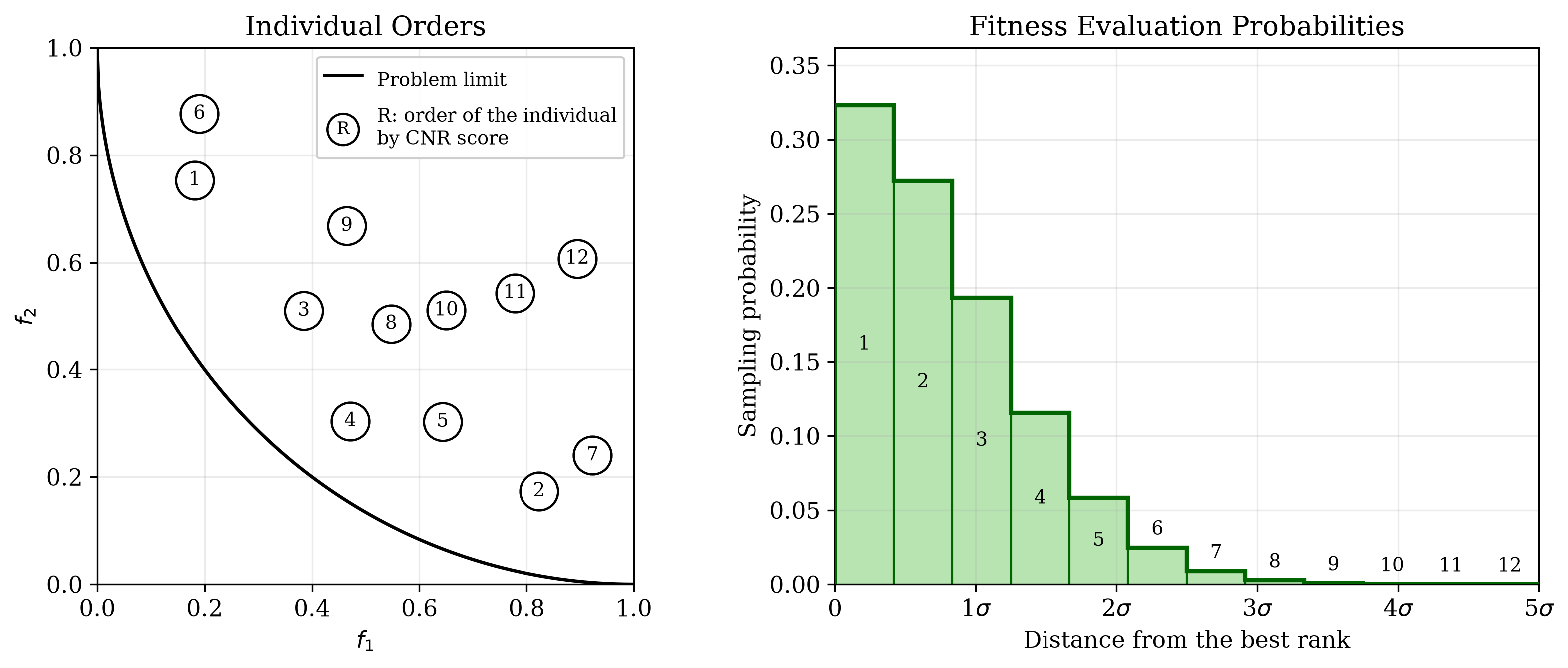}
\caption{Example calculation of fitness evaluation probabilities for a two-objective problem. The probabilities shown apply to the first pick only; they are recalculated after each pick.}
\label{fig:fig3_selection}
\end{figure}

The best-ranked individuals are not selected deterministically. Instead, the ranked population is mapped linearly onto the interval $[0, 5\sigma]$ of a half-normal distribution, and individuals are drawn without replacement with probability proportional to its density, so that the top quarter of the population receives approximately 80\% of the initial sampling probability. Evaluating the top-ranked individuals corrects overestimated predictions before they mislead the search, while the remaining probability given to lower ranks allows underestimated individuals to be evaluated and corrected \cite{jones2001taxonomy}. Evaluations freed by the lookup table, when an individual matches a previously evaluated design, are reallocated by the same sampling. Individual ranking and real evaluation selection probabilities are demonstrated in Figure \ref{fig:fig3_selection}.

Because the rank-based selection concentrates on the converging population, the remaining share is assigned to adaptive sampling to maintain the global accuracy of the surrogate. Random candidates are drawn across the design space, and those farthest from the current training data are evaluated as the adaptive points of the generation, forming $\mathcal{V}_A$ (Section~\ref{sec:data_management}). These points are selected by distance alone, independently of predicted performance and constraints, so the surrogate continues to learn across the whole design space, including infeasible regions, which reduces the risk of premature convergence to local optima. 

\subsection{Error Estimation}

The surrogate can behave differently in the local and global spaces. A large local error can cause the surrogate to miss details of the Pareto front, whereas a large global error can cause the search to converge to a local optimum. Both errors are therefore monitored.

Global and local errors are computed for each objective $j$ before retraining, in the transformed and scaled output units ($\hat{z}$). The global error is the coefficient of determination on the permanent test set $\mathcal{P}$, and the local error is computed on the held local set $\mathcal{L}$, with its denominator floored by a fraction of the spread of the problem, calculated from all real evaluations made so far:
\begin{equation}
  R^2_{\mathrm{glob},j} = 1 - \frac{\mathrm{SSE}^{\mathcal{P}}_j}{\mathrm{SST}^{\mathcal{P}}_j},
  \qquad
  R^2_{\mathrm{loc},j} = 1 - \frac{\mathrm{SSE}^{\mathcal{L}}_j}{\max\!\left(\mathrm{SST}^{\mathcal{L}}_j,\; n_L \left(\kappa\,\delta_{\mathrm{conv}}\,\sigma^{\mathcal{A}}_j\right)^{2}\right)},
\end{equation}
where $\mathrm{SSE}$ and $\mathrm{SST}$ are the sum of squared errors and the total sum of squares over the indicated set, $n_L$ is the number of points in $\mathcal{L}$, $\sigma^{\mathcal{A}}_j$ is the standard deviation of objective $j$ over the set $\mathcal{A}$ of all real evaluations stored so far (training, validation, held, and permanent test points), recomputed at every retraining, $\kappa = 50$ is a fixed factor, and $\delta_{\mathrm{conv}}$ is the convergence tolerance, which is also used in the lookup table to determine the replaceable individuals, and selected as 0.1\% by default. With these defaults, local prediction errors smaller than 5\% of $\sigma^{\mathcal{A}}_j$ no longer lower $R^2_{\mathrm{loc},j}$.

As the population converges, the held local values become nearly equal and $\mathrm{SST}^{\mathcal{L}}_j$ approaches zero, which would drive $R^2_{\mathrm{loc},j}$ to large negative values even for small prediction errors. The floor ties the local denominator to the spread of the objective over the evaluations of the run instead, so that it follows the range of values the optimization has covered rather than a fixed reference. The minima of $R^2_{\mathrm{glob},j}$ and $R^2_{\mathrm{loc},j}$ over all objectives are passed to the trust rule.


\subsection{Two-way Model Trust and Evaluation Ratio}

The model trust $MT_g$ at generation $g$ determines the share of each generation evaluated with the true fitness function, which both guides the optimization and supplies new training data. The trust is updated in two directions from the averages of the global and local coefficients of determination over the objectives, $\bar{R}^2_{\mathrm{glob}}$ and $\bar{R}^2_{\mathrm{loc}}$:
\begin{equation}
  MT_g = \min\!\left(\max\!\left(MT_{g-1},\, L_g\right),\, U_g\right),
  \qquad
  L_g = \min\!\left(\bar{R}^2_{\mathrm{glob}},\, \bar{R}^2_{\mathrm{loc}}\right),
  \quad
  U_g = \max\!\left(\bar{R}^2_{\mathrm{glob}},\, \bar{R}^2_{\mathrm{loc}}\right).
\end{equation}
The trust is raised only when both accuracies exceed it and lowered only when both fall below it, and it is otherwise left unchanged. A sudden change in one metric, such as a jump in local accuracy as the population converges, therefore does not move the trust on its own. The trust is initialized at the lower anchor $R^2_{\mathrm{start}}$, so the optimization begins with the largest share of real evaluations.

\begin{figure}[H]
\centering
\includegraphics[width=1\linewidth]{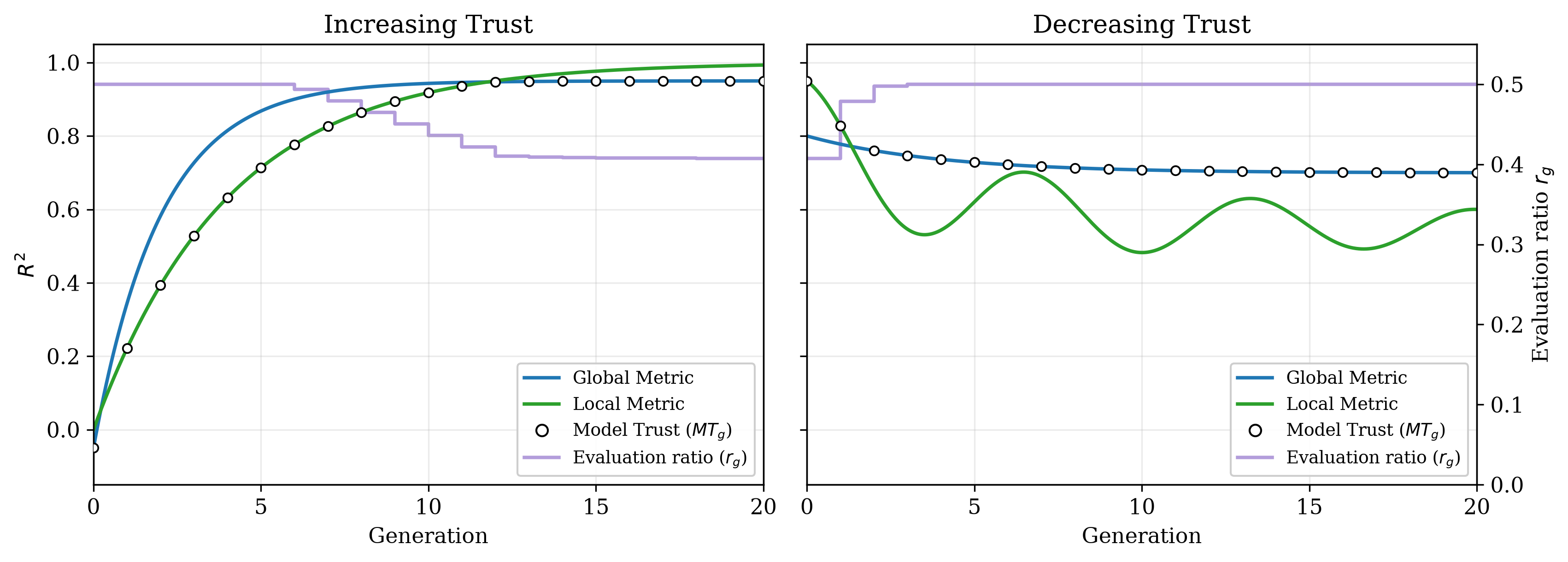}
\caption{Update of the model trust ($MT_g$) and the evaluation ratio ($r_g$) at each generation, showing how the model trust increases or decreases with global metric $\bar{R}^2_{\mathrm{glob}}$ and local metric $\bar{R}^2_{\mathrm{loc}}$.}
\label{fig:fig4_trust}
\end{figure}

The share of real evaluations $r_t$ is computed from the model trust by a logarithmic mapping between two anchor points:
\begin{equation}
\label{eq:eval_ratio}
  r_g = \mathrm{clip}\!\left( r_{\mathrm{start}} - (r_{\mathrm{start}} - r_{\mathrm{end}})\,
    \frac{\ln\!\left[(1 - R^2_{\mathrm{start}})/(1 - MT_g)\right]}{\ln\!\left[(1 - R^2_{\mathrm{start}})/(1 - R^2_{\mathrm{end}})\right]},\;
    r_{\mathrm{end}},\; r_{\mathrm{start}} \right),
\end{equation}
where $r_{\mathrm{start}}=0.5$ and $r_{\mathrm{end}}=0.05$ are the shares at the trust anchors $R^2_{\mathrm{start}}=0.75$ and $R^2_{\mathrm{end}}=0.999$. Each halving of $1-MT_g$ lowers $r_g$ by the same amount, so the reduction in real evaluations continues as the surrogate approaches high accuracy, and when the trust is lowered, $r_g$ rises along the same curve. The mapping is continuous, avoiding the jumps in the number of real evaluations that stepwise thresholds would cause. Calculation of model trust and evaluation ratio are demonstrated in Figure \ref{fig:fig4_trust}.

\subsection{Retraining Parameters}

The sigmoid linear unit (SiLU) \cite{elfwing_sigmoid-weighted_2018} based neural network is trained with mini-batches whose size grows with the training pool: for $n$ training points the batch size is $b=\operatorname{clip}\!\left(2^{\operatorname{round}(\log_2(n/250))},\,4,\,256\right)$, which keeps the number of gradient steps per epoch under 400 for up to 100,000 fitness function evaluations. As the pool grows over the run, the cost of an epoch therefore stays nearly constant instead of growing with $n$; in our runs the time of a gradient step was nearly independent of the batch size, so the training time follows the number of steps. Retraining on the whole pool with large batches performs comparably to retraining on a randomly selected subset of the points \cite{erdem_evaluating_2027}. A subset, limited to a fixed number of recent or randomly chosen points, would bound the training cost as well, but it would discard real evaluations, the most expensive resource of the method. Every evaluation therefore stays in the training pool for the rest of the run, and the growing batch size, not a shrinking data set, keeps the training time bounded.

The learning rate is halved whenever the validation loss has not improved for 30 epochs, and the training ends when the next halving would bring it below $5\times10^{-5}$, or after at most 1000 epochs; the weights with the lowest validation loss are kept, including the starting weights. The first training starts from random weights at $10^{-3}$ and therefore passes through the rates $10^{-3}$ to $6.25\times10^{-5}$. Every retraining continues from the current weights and starts at the lower rate $1.25\times10^{-4}$, so it passes only through $1.25\times10^{-4}$ and $6.25\times10^{-5}$. The lower starting rate keeps a warm-started model from oscillating away from the solution it has already found: each training period begins with a fresh Adam optimizer~\cite{kingma_adam_2015}, whose first updates have nearly the full size of the learning rate, so a large rate would disturb the converged weights before the new data could refine them. Only after sinusoidal features have been added does the next training start again at $10^{-3}$, since the new input weights start at zero and have to be learned from the beginning.

Training and validation deliberately keep data from the whole design space instead of concentrating on the current population. The training pool keeps every evaluation, the validation set always contains the initial validation share $\mathcal{V}_0$ and the space-filling adaptive points $\mathcal{V}_A$, and the global error on $\mathcal{P}$ limits the real-evaluation ratio. A model trained and validated only near the current population could fit the basin the optimizer occupies very well while losing its accuracy elsewhere; it would then predict poorly wherever the optimizer moves next, and it could not reveal a better basin that the population has not reached. \textbf{Keeping the global data in training and in validation preserves the model's ability to predict other local minima}, so the optimizer can still be guided toward a better minimum than the one its population currently occupies.

\subsection{Constraint Handling}

The surrogate predicts all outputs of the fitness function, including those that define the constraints, so the feasibility of each individual can be estimated before it is simulated~\cite{regis_evolutionary_2014, erdem2025surrogate}. In a previous engineering optimization study, surrogate-assisted constraint handling increased the fraction of feasible simulations from 40.14\% to 66.35\%, reducing the number of infeasible simulations by approximately 44\% \cite{erdem_equilibrium_2026}. OFGS adopts this built-in constraint handling to carry the same benefit over to the algorithm.

Each constraint can be handled either by elimination or by penalty. Individuals predicted to violate an \textbf{elimination constraint} are excluded from the selection of real evaluations and they are returned to the optimizer with the nadir point as their objective vector, so the evaluation budget is spent on predicted-feasible individuals. If fewer feasible individuals remain than the current evaluation budget, excluded individuals are added back in increasing order of their summed constraint violation, with each violation normalized by the standard deviation of its output.

\begin{figure}[H]
\centering
\includegraphics[width=1\linewidth]{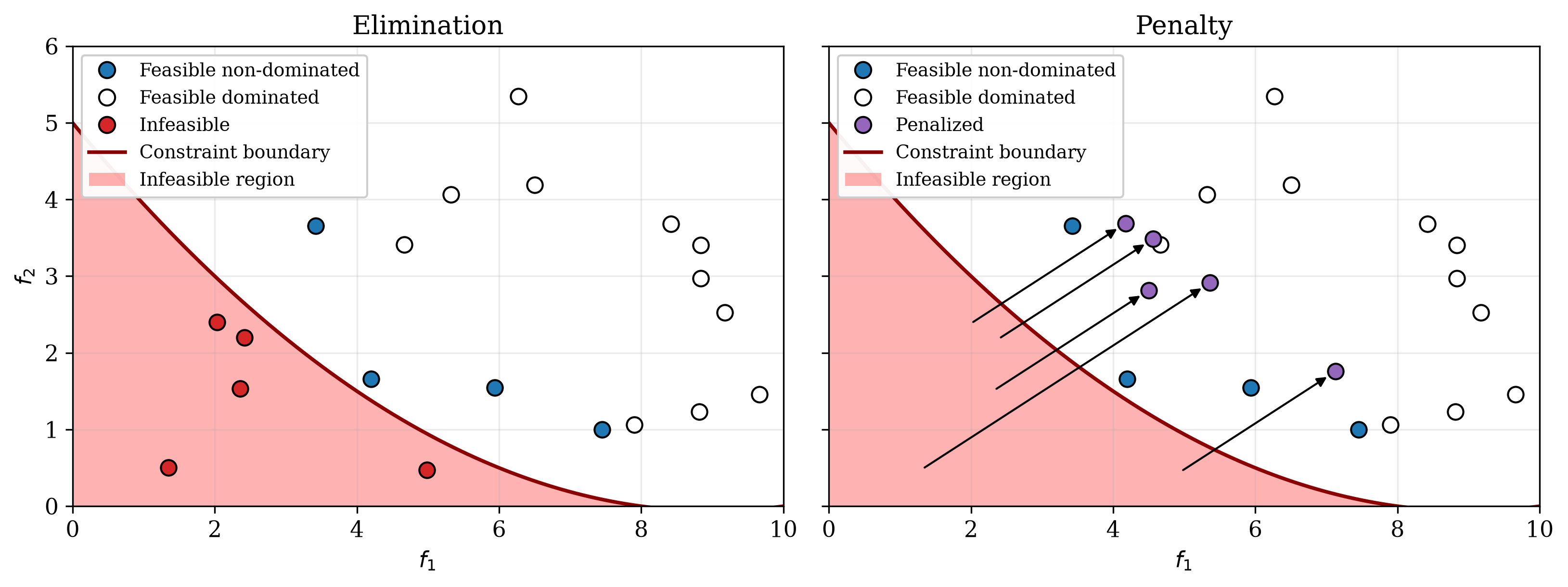}
\caption{Calculation of the elimination and penalty constraints, demonstrated on a two-objective problem.}
\label{fig:fig1_constraints}
\end{figure}

Penalty constraints~\cite{deb_efficient_2000, radaideh2021rule} instead worsen the objectives of violating individuals before selection, added for minimized objectives and subtracted for maximized ones, which lowers their probability of being selected for real evaluation. The violation $v_k$ of a breached penalty constraint $k$ is made unitless as $r_k = v_k/d_k$, where $d_k$ is the absolute value of the breached limit, or, for a limit of zero, the median absolute value of the constraint output over the initial training set; a user-defined scale can replace $d_k$. Each objective $j$ then becomes
\begin{equation}
  \tilde{f}_j = f_j \pm S_j \sum_k \left(10\,r_k + 100\,r_k^{2}\right),
\end{equation}
where $S_j$ is the absolute value of objective $j$ at the initial training point closest to the middle of the design space in rank, so that the \textbf{penalty scales with the objective it is added to.} The constants are chosen so that the linear and quadratic terms are equal at $r_k = 0.1$, i.e., a breach of 10\% of the limit, where each contributes exactly $S_j$. Below this point the linear term dominates and keeps a nonzero gradient close to the constraint boundary, where the quadratic term vanishes, while above it the quadratic term dominates and penalizes large breaches increasingly strongly. The scales $d_k$ and $S_j$ are fixed at the initialization. The initial nadir point and HV used in the convergence check are computed over feasible individuals only. Calculation of elimination and penalty constraints are demonstrated in Figure \ref{fig:fig1_constraints}.

The optimizer receives the constrained objectives, whereas all real evaluations, from both the population and adaptive sampling, enter the training set with their raw, unconstrained outputs. Elimination and penalties introduce transformations at the constraint bounds that are difficult to learn, so training on the raw outputs keeps the regression targets smooth, preventing the constraint treatment from degrading the surrogate.

\section{Framework Benchmark Results}
\label{sec:results}

The performance of OFGS is assessed with four sets of tests. The first set consists of single-objective problems, in which widely used benchmark functions are configured with a large number of input dimensions and wide input bounds. The second set consists of multi-objective problems drawn from the DTLZ and ZDT benchmark families. The third set evaluates the constraint handling capability of OFGS on the single objective welded beam design problem, which has one objective and seven constraints. The fourth set is multi-objective welded beam design problem where last 2 constraints of the previous problem were included as objectives instead. In every test, OFGS is compared against the same base optimizer run without the surrogate, so that any difference in performance can be attributed to the surrogate guidance. Each problem is solved in 20 independent runs. The mean and standard deviation of each metric are reported.

\subsection{Single-Objective Optimization}
\label{sec:results_so}

The single-objective benchmark set consists of 43 test functions in total: 13 classical functions and the 30 functions of the CEC2017 suite \cite{wu2016problem}, all configured with 30 input dimensions. The classical functions are taken from the benchmark set of a previously implemented method \cite{price2023animorphic}, using their implementations in the NEORL package \cite{radaideh2021neorl,radaideh2023neorl}. They were chosen to cover a range of landscape features that are challenging for population-based optimizers in high dimensions: unimodal functions, from the well-conditioned Sphere to poorly conditioned or steep ones (Cigar, Schwefel, Brown, and Exponential); a narrow curved valley (Rosenbrock); and highly multimodal landscapes with a large number of local optima (Rastrigin and its scaled and skewed variants, Griewank, Ackley, Schaffer, and Bohachevsky). The CEC2017 suite complements these with shifted, rotated, hybrid, and composition problems, providing a broader and more standardized basis for comparison. The input bounds of each function are listed in Table~\ref{tab:so_results}. MFO \cite{mirjalili2015moth} is used as the base optimizer, and its results are compared with those of OFGS-MFO over an equal number of generations. In OFGS-MFO, the number of real evaluations per generation changes with the accuracy of the surrogate model.

Table~\ref{tab:so_results} reports the mean and standard deviation of the best objective value found and of the total number of true function evaluations over 20 runs. MFO column lists the reference values and OFGS-MFO column lists the percentage change of each mean with respect to MFO. The convergence histories of both methods are shown in the \textbf{Supplementary Materials}. 

Although the proposed framework is designed primarily for multi-objective problems, the single-objective benchmarks are included to assess whether the surrogate-assisted framework is also beneficial in this setting. Statistically better means that the Wilcoxon rank-sum test~\cite{wilcoxon_individual_1945} (two-sided, $\alpha = 0.05$) rejects equal distributions and OFGS-MFO has the lower median; indicating consistent difference between the 20 runs. For 28 of the 43 functions, the best objective values of MFO and OFGS-MFO show no statistical difference, and OFGS-MFO is statistically better on two functions (CEC2017 F1 and F28, with mean reductions of 45.9\% and 6.6\%, respectively). On these functions, OFGS-MFO generally reaches an equivalent objective value at a substantially lower cost: it uses fewer true function evaluations than MFO on 34 of the 43 functions, with a median reduction of 33.2\%.

OFGS-MFO yields a statistically worse objective value on the remaining 13 functions. These functions fall largely into two groups. The first consists of \textbf{steep, poorly conditioned functions whose objective values grow very rapidly} away from the optimum (Schwefel, Brown, and CEC2017 F2). In these landscapes, the differences that determine the ranking of near-optimal solutions are small relative to the range of values seen during training, which makes them difficult for the surrogate to resolve. Both Schwefel and Brown used the full evaluation budget, so the deterioration is not caused by early termination. The second group consists of the CEC2017 hybrid functions, of which seven of ten (F11--F15, F17, and F19) are statistically worse, together with the composition functions F29 and F30. These functions apply different base functions to different subsets of the variables, \textbf{producing a heterogeneous, non-separable landscape that a single global surrogate approximates less accurately.} On F3, by contrast, the deterioration accompanies one of the largest evaluation reductions (78.8\%), indicating that the run terminated before the population had fully converged.

\begin{figure}[!htbp]
\centering
\includegraphics[width=\linewidth]{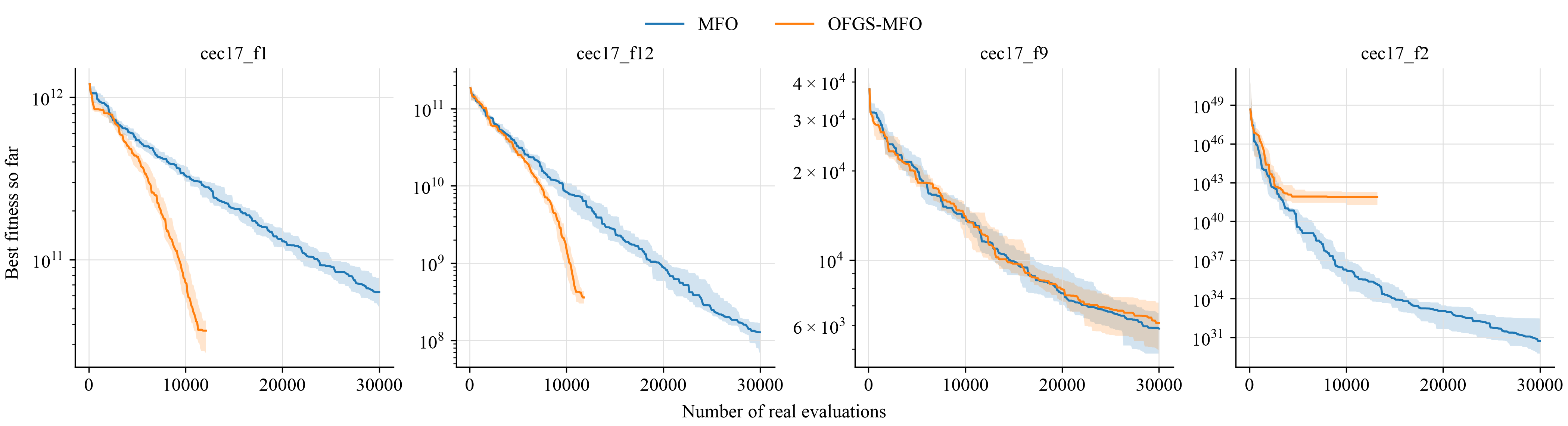}
\caption{Convergence behavior of OFGS-MFO compared with the base algorithm on selected benchmark functions, illustrating the four observed behavior types.}
\label{fig:so_behavior}
\end{figure}

Figure~\ref{fig:so_behavior} shows representative convergence curves of OFGS-MFO on the benchmark functions. Across the benchmark set, the framework shows four distinct behaviors compared with the base algorithm: (1) faster convergence, (2) faster convergence in terms of function evaluations but more generations to converge, (3) no noticeable improvement over the base algorithm, and (4) premature convergence to a local minimum. These behaviors are observed in 13, 8, 17, and 5 of the benchmark functions, respectively.

Overall, OFGS is weaker on the single-objective benchmarks compared to multi-objective problems it is designed for. The surrogate model trains well on most smooth and moderately multimodal functions, reaching $R^2_\mathrm{local} > 0.95$ and $R^2_\mathrm{global} > 0.95$ at the final generation on 26 of the 43 functions, but its accuracy drops on highly multimodal landscapes such as Ackley, Schaffer, and several CEC2017 functions. Where the surrogate model is accurate, a larger population with the same number of real evaluations but more predicted individuals per generation is expected to improve the objective values. Maintaining separate local and global surrogate models is another option, which is left for future work.

\begin{footnotesize}
\setlength{\tabcolsep}{4pt}
\begin{longtable}{lc|cc|cc}
\caption{Single-objective benchmark results (minimization) over 20 runs ($D = 30$). MFO columns give the mean $\pm$ standard deviation; OFGS-MFO columns give the percentage change of the mean with respect to MFO, $\Delta = 100\,(\bar{f}_{\text{OFGS-MFO}} - \bar{f}_{\text{MFO}})/|\bar{f}_{\text{MFO}}|$. Negative $\Delta$ best objective indicates a lower (better) best objective value, and negative $\Delta$ Evaluations indicates fewer true function evaluations for OFGS-MFO. Superscripts $^{+}$/$^{-}$ mark a statistically significant improvement/deterioration of OFGS-MFO relative to MFO according to the Wilcoxon rank-sum test at a significance level of $\alpha = 0.05$; no superscript indicates no significant difference.}
\label{tab:so_results} \\
\hline
 & & \multicolumn{2}{c|}{MFO} & \multicolumn{2}{c}{OFGS-MFO} \\
Function & Bounds & Best objective & Evaluations & $\Delta$ Best obj. (\%) & $\Delta$ Evals.\ (\%) \\
\hline
\endfirsthead
\multicolumn{6}{l}{\textit{Table~\ref{tab:so_results} continued}} \\
\hline
 & & \multicolumn{2}{c|}{MFO} & \multicolumn{2}{c}{OFGS-MFO} \\
Function & Bounds & Best objective & Evaluations & $\Delta$ Best obj. (\%) & $\Delta$ Evals.\ (\%) \\
\hline
\endhead
\hline
\multicolumn{6}{l}{\textsuperscript{a} $|\Delta| > 1000\%$; reported as the ratio $\bar{f}_{\text{OFGS-MFO}}/\bar{f}_{\text{MFO}}$ instead.} \\
\endlastfoot
\multicolumn{2}{l|}{\textit{Classical functions}} & & & & \\
Sphere & $[-5.12, 5.12]^D$ & $4.77 \pm 1.8$ & 30000 & $-2.0$ & $-43.2$ \\
Cigar & $[-100, 100]^D$ & $1.78{\times}10^{9} \pm 6.4{\times}10^{8}$ & 30000 & $+12.3$ & $-43.2$ \\
Rosenbrock & $[-5, 10]^D$ & $33240 \pm 48000$ & 30000 & $-22.1$ & $-35.4$ \\
Bohachevsky & $[-100, 100]^D$ & $7364 \pm 6200$ & 30000 & $-18.6$ & $-44.9$ \\
Griewank & $[-600, 600]^D$ & $17.4 \pm 6.3$ & 30000 & $+11.6$ & $-42.7$ \\
Rastrigin & $[-5.12, 5.12]^D$ & $162 \pm 30$ & 30000 & $-7.2$ & $-19.4$ \\
Ackley & $[-32.768, 32.768]^D$ & $10.6 \pm 1.0$ & 30000 & $+2.6$ & $0.0$ \\
Rastrigin (scaled) & $[-5.12, 5.12]^D$ & $356 \pm 85$ & 30000 & $+0.9$ & $-40.4$ \\
Rastrigin (skewed) & $[-5.12, 5.12]^D$ & $351 \pm 61$ & 30000 & $+1.9$ & $-48.4$ \\
Schaffer & $[-100, 100]^D$ & $171 \pm 21$ & 30000 & $-3.4$ & $0.0$ \\
Schwefel & $[-100, 100]^D$ & $1.15{\times}10^{10} \pm 5.1{\times}10^{10}$ & 30000 & $\times 1.2{\times}10^{19}$$^{\text{a},-}$ & $0.0$ \\
Brown & $[-1, 4]^D$ & $4.79 \pm 2.4$ & 30000 & $+381.4$$^{-}$ & $0.0$ \\
Exponential & $[-1, 1]^D$ & $-0.914 \pm 0.032$ & 30000 & $+0.5$ & $-40.4$ \\
\hline
\multicolumn{2}{l|}{\textit{CEC2017 functions}} & & & & \\
F1 & $[-100, 100]^D$ & $6.49{\times}10^{10} \pm 2.5{\times}10^{10}$ & 30000 & $-45.9$$^{+}$ & $-62.4$ \\
F2 & $[-100, 100]^D$ & $2.42{\times}10^{33} \pm 8.9{\times}10^{33}$ & 30000 & $\times 5.7{\times}10^{8}$$^{\text{a},-}$ & $-60.3$ \\
F3 & $[-100, 100]^D$ & $1.64{\times}10^{5} \pm 31000$ & 30000 & $+15.4$$^{-}$ & $-78.8$ \\
F4 & $[-100, 100]^D$ & $749 \pm 140$ & 30000 & $-4.7$ & $-24.5$ \\
F5 & $[-100, 100]^D$ & $670 \pm 29$ & 30000 & $+1.5$ & $-2.2$ \\
F6 & $[-100, 100]^D$ & $648 \pm 10$ & 30000 & $-0.9$ & $0.0$ \\
F7 & $[-100, 100]^D$ & $1071 \pm 48$ & 30000 & $+1.2$ & $-34.2$ \\
F8 & $[-100, 100]^D$ & $993 \pm 28$ & 30000 & $-0.7$ & $-1.0$ \\
F9 & $[-100, 100]^D$ & $5910 \pm 1400$ & 30000 & $+3.3$ & $0.0$ \\
F10 & $[-100, 100]^D$ & $5416 \pm 490$ & 30000 & $+1.3$ & $0.0$ \\
F11 & $[-100, 100]^D$ & $3161 \pm 1700$ & 30000 & $+337.5$$^{-}$ & $-77.4$ \\
F12 & $[-100, 100]^D$ & $3.69{\times}10^{8} \pm 9.9{\times}10^{8}$ & 30000 & $+2.9$$^{-}$ & $-62.2$ \\
F13 & $[-100, 100]^D$ & $4.21{\times}10^{7} \pm 1.6{\times}10^{8}$ & 30000 & $+220.8$$^{-}$ & $-64.3$ \\
F14 & $[-100, 100]^D$ & $3.09{\times}10^{5} \pm 5.1{\times}10^{5}$ & 30000 & $+12.4$$^{-}$ & $-78.1$ \\
F15 & $[-100, 100]^D$ & $38330 \pm 38000$ & 30000 & $\times 243.6$$^{\text{a},-}$ & $-65.1$ \\
F16 & $[-100, 100]^D$ & $2900 \pm 290$ & 30000 & $-3.6$ & $-21.3$ \\
F17 & $[-100, 100]^D$ & $2262 \pm 200$ & 30000 & $+22.4$$^{-}$ & $-33.2$ \\
F18 & $[-100, 100]^D$ & $4.42{\times}10^{6} \pm 5.9{\times}10^{6}$ & 30000 & $-11.2$ & $-76.1$ \\
F19 & $[-100, 100]^D$ & $1.13{\times}10^{7} \pm 5.0{\times}10^{7}$ & 30000 & $+147.0$$^{-}$ & $-60.0$ \\
F20 & $[-100, 100]^D$ & $2501 \pm 200$ & 30000 & $+0.4$ & $0.0$ \\
F21 & $[-100, 100]^D$ & $2482 \pm 44$ & 30000 & $-0.3$ & $-1.7$ \\
F22 & $[-100, 100]^D$ & $5141 \pm 1900$ & 30000 & $+6.8$ & $0.0$ \\
F23 & $[-100, 100]^D$ & $2814 \pm 23$ & 30000 & $0.0$ & $-11.6$ \\
F24 & $[-100, 100]^D$ & $2967 \pm 21$ & 30000 & $0.0$ & $-30.3$ \\
F25 & $[-100, 100]^D$ & $3177 \pm 170$ & 30000 & $-1.0$ & $-14.6$ \\
F26 & $[-100, 100]^D$ & $5554 \pm 300$ & 30000 & $-0.3$ & $-5.7$ \\
F27 & $[-100, 100]^D$ & $3232 \pm 15$ & 30000 & $+0.1$ & $-40.6$ \\
F28 & $[-100, 100]^D$ & $3773 \pm 370$ & 30000 & $-6.6$$^{+}$ & $-14.6$ \\
F29 & $[-100, 100]^D$ & $4069 \pm 230$ & 30000 & $+17.6$$^{-}$ & $-32.1$ \\
F30 & $[-100, 100]^D$ & $5.26{\times}10^{5} \pm 6.4{\times}10^{5}$ & 30000 & $\times 64.0$$^{\text{a},-}$ & $-58.5$ \\
\end{longtable}
\end{footnotesize}

SO SELECTED FITNESS a b c d: 13 8 17 5

\subsection{Multi-Objective Optimization}
\label{sec:results_mo}

The multi-objective tests use the DTLZ1--DTLZ7 \cite{deb_scalable_2002} and ZDT1--ZDT4 and ZDT6 \cite{zitzler_comparison_2000} benchmark families. Together, these families cover linear, concave, convex, disconnected, and degenerate Pareto fronts, as well as multimodal and biased objective landscapes, so they test whether the surrogate can guide the search toward fronts of varying geometry. NSGA-III \cite{deb_evolutionary_2014} is used as the base optimizer, and its results are compared with OFGS-NSGA-III results. The number of objectives and decision variables used for each problem is given in Table~\ref{tab:mo_results}. The table also lists the mean and standard deviation of the cumulative HV and of the total number of true function evaluations over 20 runs for NSGA-III, and the percentage change of each mean for OFGS-NSGA-III. The convergence histories of both methods are shown in the \textbf{Supplementary Materials}. 


Across both benchmark families, OFGS-NSGA-III reaches a HV statistically equivalent to or better than that of NSGA-III on 8 of the 12 problems, while requiring fewer true function evaluations on every problem, with reductions between 22.1\% and 86.5\% (median 78.2\%). The HV is statistically higher on DTLZ5 and shows no significant difference on DTLZ1--DTLZ3, ZDT1, ZDT3, ZDT4, and ZDT6. The largest savings occur on problems with smooth, unimodal objectives (ZDT1--ZDT3 and DTLZ2, DTLZ5--DTLZ7), where the surrogate approximates the objectives accurately and OFGS-NSGA-III terminates after roughly 13--22\% of the evaluations used by NSGA-III. The savings are smaller on the multimodal problems (DTLZ1, DTLZ3, and ZDT4) and on the biased problems (DTLZ4 and ZDT6), where the population requires more generations to escape local fronts or to cover regions of low solution density.

OFGS-NSGA-III yields a statistically lower HV on DTLZ4, DTLZ6, DTLZ7, and ZDT2. In all four cases the loss is small, at most 0.55\% (ZDT2), compared with evaluation reductions of 31.5--86.5\%. These problems have fronts that are difficult to cover uniformly: DTLZ4 has a strongly biased solution density, DTLZ6 combines a degenerate front with a biased distance function, DTLZ7 has a disconnected front, and the non-convex front of ZDT2 tends to cause a loss of spread toward its extremes. On such fronts, small errors in the predicted objectives can misplace candidates along the front, and the earlier termination leaves fewer generations to refine the distribution of solutions. Overall, in contrast with the single-objective results, OFGS-NSGA-III preserves the HV on most multi-objective problems while reducing the evaluation cost significantly, which is consistent with the setting the framework was designed for.

\begin{table}[htbp]
\centering
\caption{Multi-objective benchmark results over 20 runs. NSGA-III columns give the mean $\pm$ standard deviation; OFGS-NSGA-III columns give the percentage change of the mean with respect to NSGA-III, $\Delta = 100\,(\bar{x}_{\text{OFGS-NSGA-III}} - \bar{x}_{\text{NSGA-III}})/|\bar{x}_{\text{NSGA-III}}|$. Positive $\Delta$ HV indicates a higher (better) cumulative HV, and negative $\Delta$ Evaluations indicates fewer true function evaluations for OFGS-NSGA-III. Superscripts $^{+}$/$^{-}$ mark a statistically significant improvement/deterioration of OFGS-NSGA-III relative to NSGA-III; no superscript indicates no significant difference.}
\label{tab:mo_results}
\setlength{\tabcolsep}{4pt}
\begin{tabular}{lcc|cc|cc}
\hline
 & & & \multicolumn{2}{c|}{NSGA-III} & \multicolumn{2}{c}{OFGS-NSGA-III} \\
Problem & Objectives & Dimensions & Cumulative HV & Evaluations & $\Delta$ Cumulative HV (\%) & $\Delta$ Evals.\ (\%) \\
\hline
DTLZ1 & 3 & 30 & $9.38{\times}10^{9} \pm 8.5{\times}10^{4}$ & 30000 & $0.00$ & $-62.3$ \\
DTLZ2 & 3 & 30 & $196.651 \pm 0.026$ & 30000 & $0.00$ & $-79.1$ \\
DTLZ3 & 3 & 30 & $8.81{\times}10^{10} \pm 2.4{\times}10^{6}$ & 30000 & $0.00$ & $-55.9$ \\
DTLZ4 & 3 & 30 & $250.175 \pm 0.112$ & 30000 & $-0.10$$^{-}$ & $-31.5$ \\
DTLZ5 & 3 & 30 & $213.645 \pm 0.113$ & 30000 & $+0.04$$^{+}$ & $-78.2$ \\
DTLZ6 & 3 & 30 & $21273.3 \pm 0.66$ & 30000 & $-0.01$$^{-}$ & $-78.1$ \\
DTLZ7 & 3 & 30 & $21.1677 \pm 0.0433$ & 30000 & $-0.21$$^{-}$ & $-78.4$ \\
\hline
ZDT1 & 2 & 30 & $6.94307 \pm 0.0073$ & 30000 & $0.00$ & $-85.7$ \\
ZDT2 & 2 & 30 & $6.9365 \pm 0.024$ & 30000 & $-0.55$$^{-}$ & $-86.5$ \\
ZDT3 & 2 & 30 & $7.65854 \pm 0.014$ & 30000 & $-0.01$ & $-85.1$ \\
ZDT4 & 2 & 30 & $773.805 \pm 7.73$ & 30000 & $+0.22$ & $-22.1$ \\
ZDT6 & 2 & 30 & $5.4254 \pm 0.741$ & 30000 & $+2.32$ & $-53.4$ \\
\hline
\end{tabular}
\end{table}

The evaluation savings in Table~\ref{tab:mo_results} are measured against NSGA-III runs that continue until the evaluation budget is depleted. When both optimizers instead \textbf{stop after 20 consecutive generations without improvement in HV}, NSGA-III uses a mean of 23,249 and a median of 21,385 evaluations, and the savings of OFGS-NSGA-III decrease to a mean of 57.3\% and a median of 70.2\%, remaining above 50\% on 9 of the 12 problems. The smallest savings occur on DTLZ4 (7.3\%) and ZDT6 (37.6\%), and on ZDT4, OFGS-NSGA-III requires 10.3\% more evaluations because NSGA-III stops early in all 20 runs, likely after stagnating on one of the many local fronts of this multimodal problem; OFGS-NSGA-III continues the search and reaches a slightly higher HV. The HV comparison is otherwise unaffected by the stopping criterion. The HV changes range from $-0.60\%$ (ZDT2) to $+2.15\%$ (ZDT6), and the same four problems show a significantly lower HV with losses of similar magnitude.

\begin{figure}[!htbp]
\centering
\includegraphics[width=\linewidth]{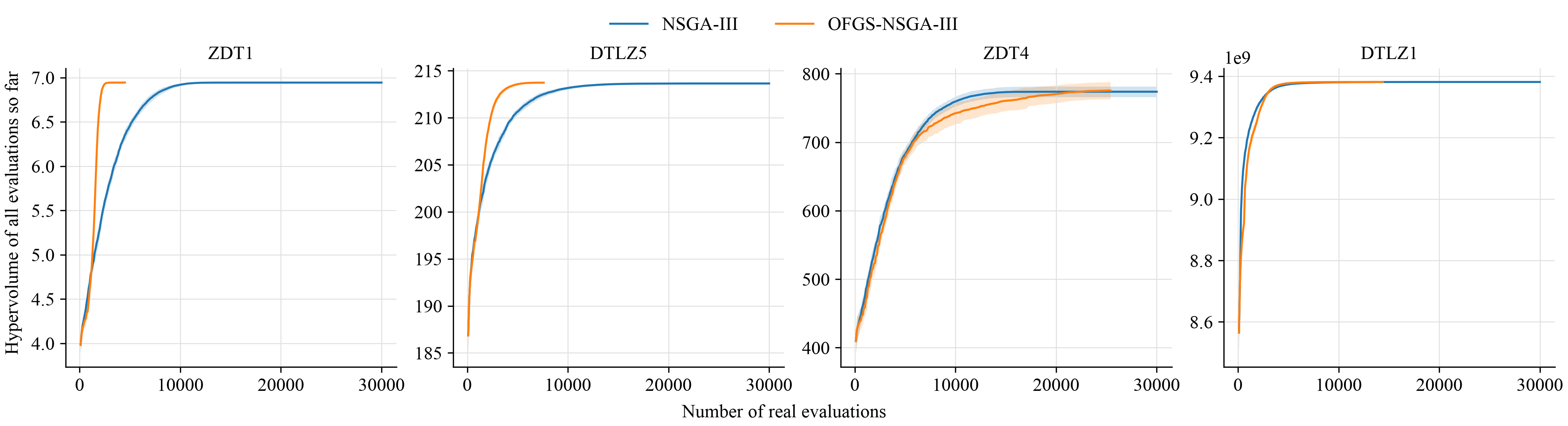}
\caption{Hypervolume convergence of OFGS-NSGA-III compared with the base algorithm on selected multi-objective benchmark problems, illustrating the two observed behavior types.}
\label{fig:mo_behavior}
\end{figure}

Figure~\ref{fig:mo_behavior} shows the convergence behavior of OFGS-NSGA-III on the multi-objective problems. The first two panels show problems where OFGS-NSGA-III converges faster than the base optimizer in terms of fitness function evaluations, and the last two panels show problems where both converge at the same rate. In terms of fitness function evaluations, the framework converges faster on 9 test problems and at the same rate on the remaining 4.

\subsection{Single-Objective Engineering Optimization with Constraint Handling}
\label{sec:results_so_constraint}

The constraint handling capability of OFGS is tested on the welded beam design problem \cite{radaideh2021neorl,radaideh2023neorl}, in which the fabrication cost of a welded beam is minimized subject to seven constraints on shear stress, bending stress, buckling load, end deflection, and geometry. MFO is used as the base optimizer, and its results are compared with those of OFGS-MFO.

\begin{figure}[!h]
\centering
\includegraphics[width=1\linewidth]{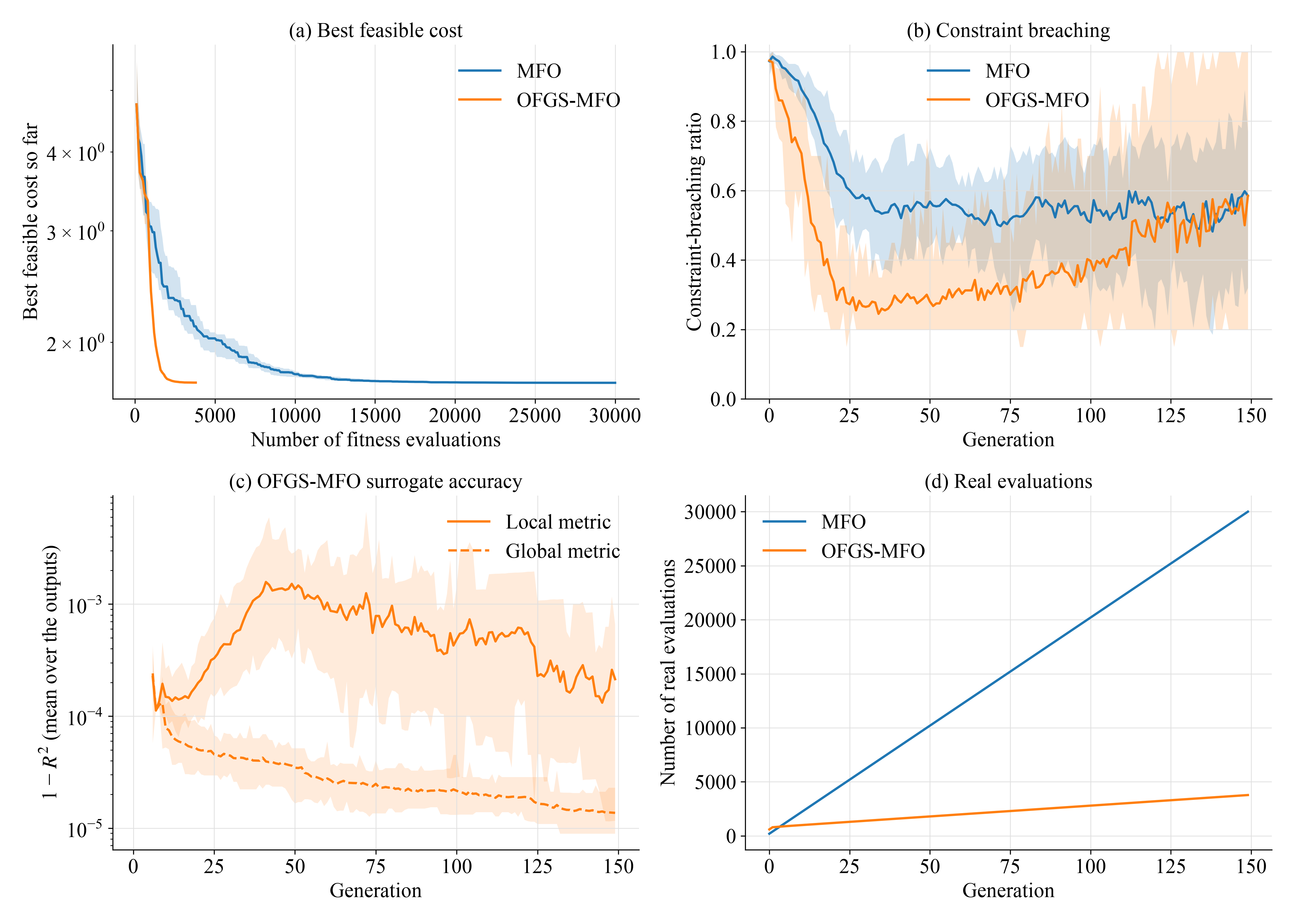}
\caption{The performances of MFO and OFGS-MFO in the welded beam design problem: (a) best feasible cost versus the number of real evaluations; (b) constraint-breaching ratio of the real evaluations per generation; (c) $1-R^2$ of the local and global metrics of the OFGS-MFO surrogate model, averaged over the model outputs; (d) cumulative number of real evaluations. Panels show the mean over the runs with the minimum--maximum band.}
\label{fig:so_constraint}
\end{figure}

Table~\ref{tab:soo_constraint_results} summarizes the final results over 20 runs. OFGS-MFO converges faster than MFO for the same number of real evaluations: after 2000 real evaluations, the median best feasible cost is 1.750 for OFGS-MFO and 2.449 for MFO. The constraint-breaching ratio of OFGS-MFO drops faster than that of MFO in the early generations (0.34 versus 0.68 at generation 20) and becomes equal at the end, as both populations gather at the constraint boundary where the optimum lies. The global error decreases throughout the run, while the local error rises as the search moves from exploration to the region of the optimum, peaking around generation 40, and decreases again as the model learns that region. The number of real evaluations stays low because both $R^2_\mathrm{local}$ and $R^2_\mathrm{global}$ exceed 0.999 from the first retraining onward and remain high enough for the algorithm to trust the model. As a result, OFGS-MFO reaches comparable cost values with considerably fewer real evaluations. Fig.~\ref{fig:so_constraint} shows the best feasible cost as a function of the number of real evaluations, and the constraint-breaching ratio, the local and global errors of the surrogate model, and the cumulative number of real evaluations as functions of generation. 

\begin{table}
\centering
\caption{Welded beam design results over 20 runs. Percentages give the change with respect to MFO. The superscript $^{-}$ marks a statistically significant deterioration of OFGS-MFO relative to MFO. Constraint-breach is the number of real evaluations that violate at least one constraint, its ratio is constraint-breaching shown as a fraction of all real evaluations.}
\label{tab:soo_constraint_results}
\begin{tabular}{lcccc}
\hline
Method & Real evaluations & Cost & Constraint-breach & Constraint-breaching ratio \\
\hline
MFO & 30000 & 1.7250 & 17778 & 0.593 \\
OFGS-MFO & 3778.5 ($-87.4\%$) & 1.7297 ($+0.27\%$)$^{-}$ & 2003.8 & 0.530 \\
\hline
\end{tabular}
\end{table}

\subsection{Multi-Objective Engineering Optimization with Constraint Handling}
\label{sec:results_mo_constrained}

The constraint handling capability of OFGS in the multi-objective setting is tested on a multi-objective version of the welded beam design problem \cite{radaideh2023neorl}. Three objectives are minimized simultaneously: the fabrication cost of the welded beam, the end deflection of the beam, and the buckling-load margin of the bar. The end deflection and the buckling load are constraints in the original problem ($\delta \le 0.25$ and $P_c \ge 6000$); for this test they are converted into the objectives as $\delta - 0.25$ and $6000 - P_c$. The remaining five constraints on shear stress, bending stress, and geometry are kept. NSGA-III is used as the base optimizer, and its results are compared with those of OFGS-NSGA-III.

The hypervolume is computed from the feasible real evaluations of a run. To give both methods the same scale, each objective is normalized by the ideal and nadir points of the feasible real evaluations of all runs of both methods, and the hypervolume is measured with respect to the reference point in every normalized objective.

\begin{table}
\centering
\caption{Multi-objective welded beam design results averaged over 20 runs. Percentages give the change with respect to NSGA-III. The hypervolume difference is not statistically significant. Constraint-breach is the number of real evaluations that violate at least one constraint, its ratio is constraint-breaching shown as a fraction of all real evaluations.}
\label{tab:moo_constraint_results}
\begin{tabular}{lcccc}
\hline
Method & Real evaluations & Hypervolume & Constraint-breach & Constraint-breaching ratio \\
\hline
NSGA-III & 30000 & 0.8123 & 19144 & 0.638 \\
OFGS-NSGA-III & 5087.3 ($-83.0\%$) & 0.8083 ($-0.49\%$) & 2272.1 & 0.447 \\
\hline
\end{tabular}
\end{table}

\begin{figure}[!h]
\centering
\includegraphics[width=1\linewidth]{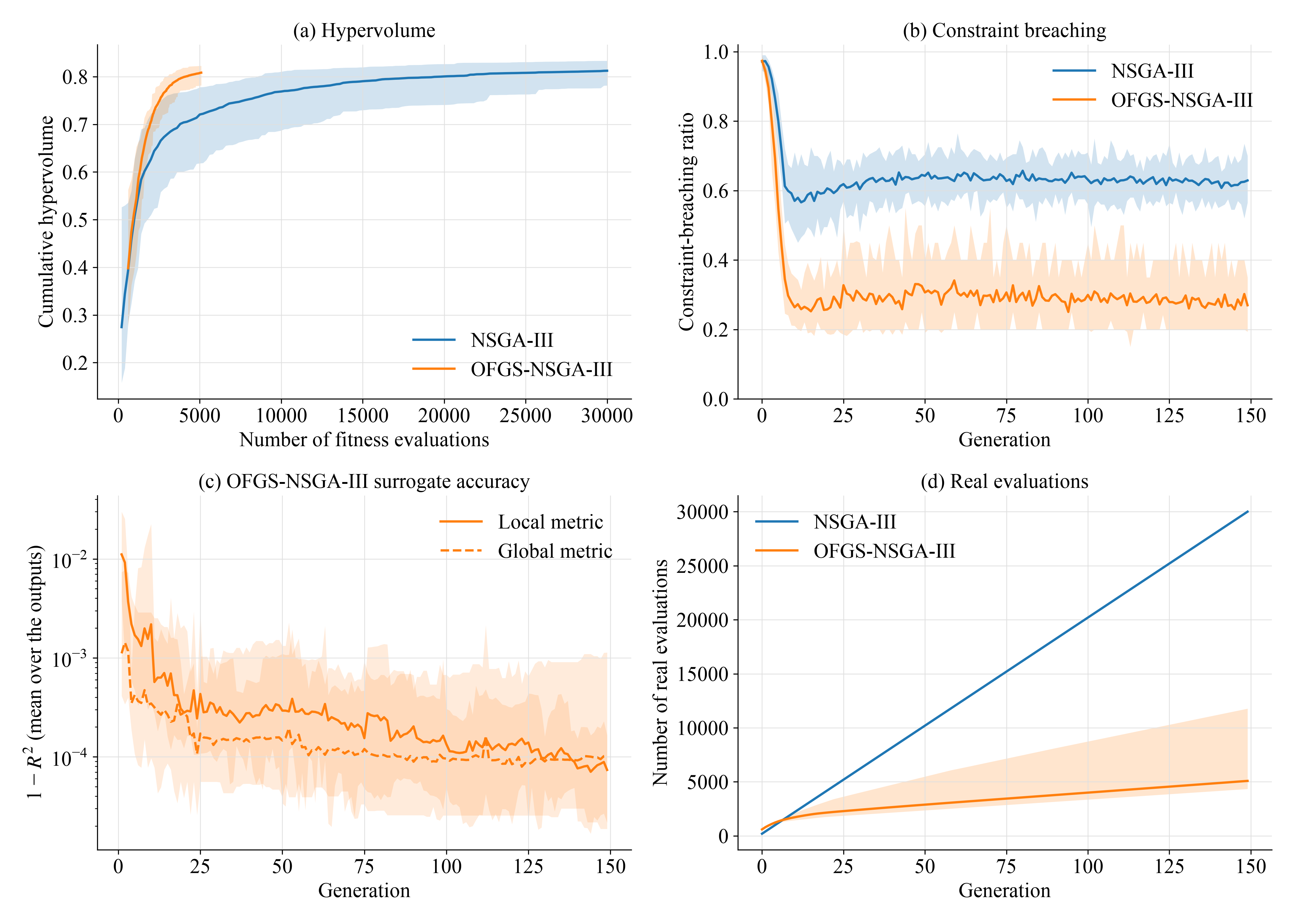}
\caption{The performances of NSGA-III and OFGS-NSGA-III in multi-objective welded beam design: (a) hypervolume of the feasible real evaluations versus the number of real evaluations; (b) constraint-breaching ratio of the real evaluations per generation; (c) $1-R^2$ of the local and global metrics of the OFGS-NSGA-III surrogate model, averaged over the model outputs; (d) cumulative number of real evaluations. All panels show the mean over the runs with the minimum--maximum band.}
\label{fig:mo_constraint}
\end{figure}

Table~\ref{tab:moo_constraint_results} summarizes the final results over 20 runs. The hypervolume of OFGS-NSGA-III increases faster than that of NSGA-III for the same number of real evaluations: after 2000 real evaluations, the mean hypervolume is 0.707 for OFGS-NSGA-III and 0.627 for NSGA-III, and after 5000 it is 0.806 and 0.721. The constraint-breaching ratio of OFGS-NSGA-III drops from 0.97 in the initial population to about 0.26 by generation 10 and stays near 0.3 for the rest of the run, about half that of NSGA-III, which remains near 0.63. Unlike in the single-objective case, the two ratios do not converge at the end of the run. Both the local and global errors decrease over the run, the local error from $1.1\times10^{-2}$ to $7\times10^{-5}$, keeping the number of real evaluations low. As a result, OFGS-NSGA-III reaches comparable hypervolume values with considerably fewer real evaluations. Fig.~\ref{fig:mo_constraint} shows the hypervolume of the feasible real evaluations as a function of the number of real evaluations, and the constraint-breaching ratio, the local and global errors of the surrogate model, and the cumulative number of real evaluations as functions of generation. 

\section{Limitations}
\label{sec:limitations}

OFGS is designed for a specific class of problems and has three main limitations. First, the NN surrogate requires \textbf{sufficient training data}, so the framework suits optimization tasks with budgets of thousands of evaluations rather than the few hundred targeted by Gaussian-process-based SAEAs. Second, the \textbf{fitness function must be expensive} relative to surrogate training and prediction; for inexpensive functions, the overhead of retraining the surrogate at every generation can exceed the savings in true evaluations, which is why OFGS targets expensive engineering simulations. Third, the surrogate has difficulty representing \textbf{steep objectives that grow rapidly away from the optimum} and \textbf{heterogeneous landscapes} such as the CEC2017 hybrid functions, which leads to a significantly worse objective value on several single-objective benchmarks (Section~\ref{sec:results_so}). The input and output transformation layers did not resolve this issue, possibly because the available training data are insufficient to capture such landscapes. 

\section{Conclusions}
\label{sec:conclusions}

This study presented OFGS, a surrogate-assisted framework that reduces the number of expensive fitness function evaluations required by population-based optimizers. Its central idea is to use every available real evaluation to build an accurate surrogate model: the data are separated into six groups, the training pool $\mathcal{T}$, the permanent test set $\mathcal{P}$, the initial validation set $\mathcal{V}_0$, the local set $\mathcal{L}$, and the local and adaptive validation sets $\mathcal{V}_L$ and $\mathcal{V}_A$, each with a distinct role in training, validation, and error estimation. Automatic input and output transformations allow the neural-network surrogate model to train on comparatively small datasets, and a two-way trust rule based on the local and global errors adjusts the evaluation ratio dynamically and decides which individuals receive a real evaluation. The framework was tested on 43 single-objective benchmark functions, 12 multi-objective benchmarks, and constrained single- and multi-objective engineering problems, each with 20 independent runs.

On the multi-objective benchmarks, OFGS-NSGA-III reduced the number of real evaluations by 22--87\,\% (median 78\,\%) relative to NSGA-III, with a negligible loss in hypervolume (at most 0.6\,\%). The constrained engineering problems show the same behavior: on the single- and multi-objective welded beam designs, OFGS used 87\,\% and 83\,\% fewer real evaluations, respectively, and reached solutions within 0.5\,\% of those of the base optimizers, while the number of constraint-breaching real evaluations decreased by \%29.94 in the multi-objective problem. For expensive fitness functions, OFGS substantially reduces the optimization cost at nearly unchanged solution quality.

On the single-objective benchmarks, the results are mixed. OFGS-MFO used fewer real evaluations on 34 of the 43 functions with no loss in final fitness on most of them, but on 13 functions, mostly CEC2017 hybrid and composition functions with a large range of objective values, its final fitness was considerably worse. OFGS can therefore also be applied to single-objective problems, provided that the objective does not change steeply over the search space.

Future work may address the limitations in Section~\ref{sec:limitations} by reducing the surrogate's data requirement, for example through multifidelity training data~\cite{eaheart2026multifidelity}, and by using separate but coupled local and global surrogates, so that global data do not degrade local predictions near the optimum. Since OFGS requires no changes to the optimizer's operators, a single surrogate could also be shared across the optimizers in an ensemble algorithm~\cite{radaideh2022pesa,erdem2026maeo,price2023animorphic}, training on the true evaluations of all optimizers and potentially reducing the data requirement further.

\section*{Data Availability}
\label{sec:avail}



Currently, the authors possess, in a private GitHub repository, all the data and codes needed to reproduce the results in this work. To ensure confidentiality of this research, the authors will make this repository public during an advanced stage of the review process, and it will be listed under our research group's public GitHub page: 

\url{https://github.com/aims-umich}.

\section*{Acknowledgment}

This work is sponsored by the Department of Energy Office of Nuclear Energy's Distinguished Early Career Program (Award number: DE-NE0009424), which is administered by the Nuclear Energy University Program. 

\section*{AI Use Statement}
The authors acknowledge the use of generative AI in the generation of functions described in Section \ref{sec:framework}, and to generate the plotting scripts of figures in Section \ref{sec:results}. All AI-assisted code was reviewed and tested
by the authors. Generative AI was also used for language editing. The scientific content, arguments, and conclusions were developed and verified by the authors. The authors take full responsibility for the final content and conclusions.

\section*{CRediT Author Statement}

\begin{itemize}
    \item \textbf{Omer F. Erdem}: Conceptualization, Methodology, Software, Validation, Data Curation, Formal analysis, Visualization, Investigation, Writing - Original Draft. 
    \item \textbf{Majdi I. Radaideh}: Conceptualization, Methodology, Funding acquisition, Supervision, Resources, Project administration, Writing - Review and Edit.
\end{itemize}

\bibliographystyle{elsarticle-num}
\setlength{\bibsep}{0pt plus 0.3ex}
{
\footnotesize
\bibliography{references}}

\clearpage

\clearpage
\appendix
\setcounter{section}{0}
\setcounter{figure}{0}
\setcounter{table}{0}
\renewcommand{\thesection}{S\arabic{section}}
\renewcommand{\thefigure}{S\arabic{figure}}
\renewcommand{\thetable}{S\arabic{table}}

\begin{center}
{\Large\bfseries Supplementary Materials}
\end{center}

\section{Single-Objective Benchmark Results}
\label{sec:supp_so}

The following figures show the performance of OFGS in single-objective benchmark problems.

\begin{figure}[H]
\centering
\includegraphics[width=0.8\linewidth]{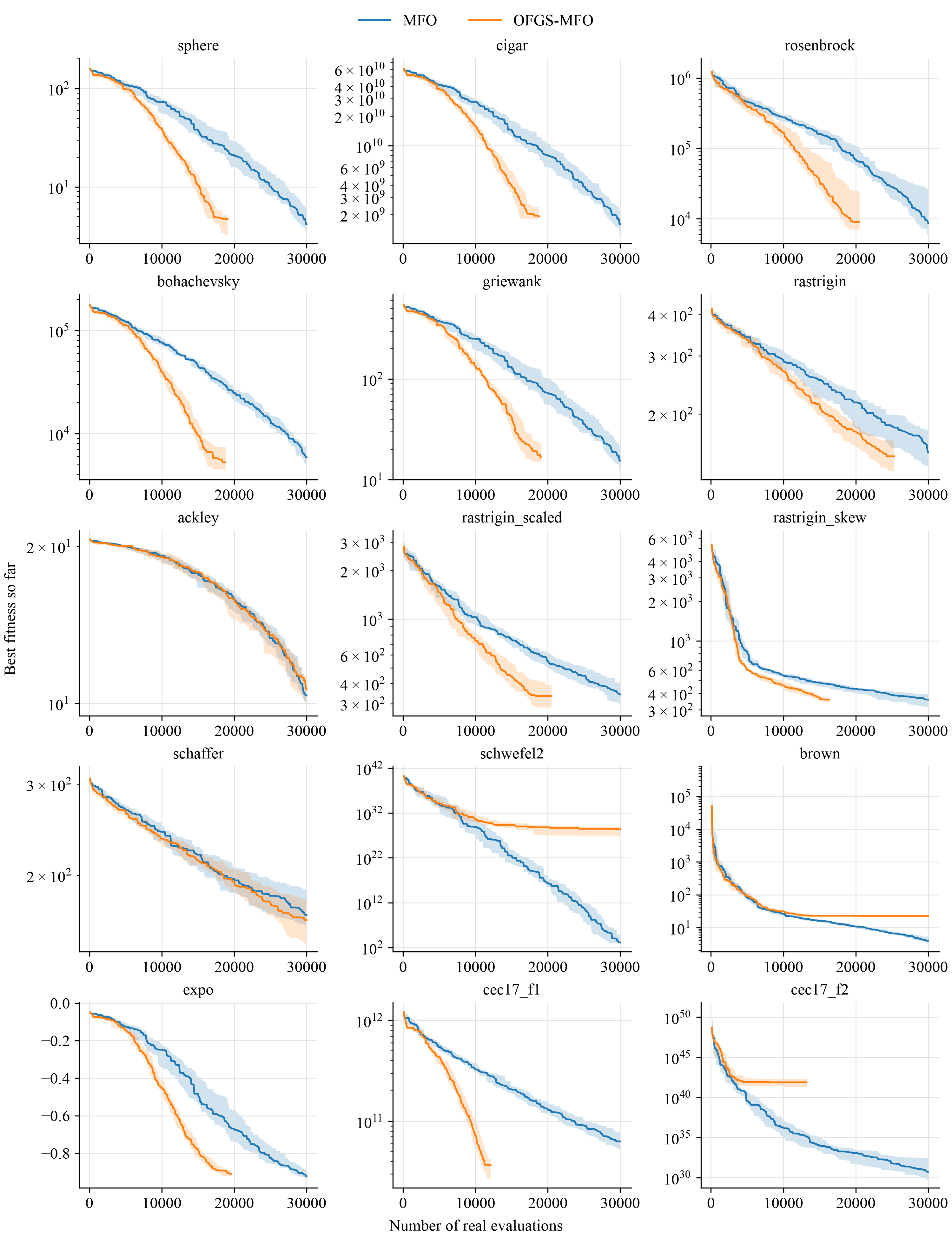}
\caption{Best fitness so far versus the number of real evaluations for MFO and OFGS-MFO on the 13 classical functions and CEC2017 F1--F2 ($D = 30$, 20 independent runs). Lines show the median and shaded areas the 25--75\,\% range over the runs; a run that ends early keeps its final value.}
\label{fig:supp_so_fitness_1}
\end{figure}

\begin{figure}[H]
\centering
\includegraphics[width=0.9\linewidth]{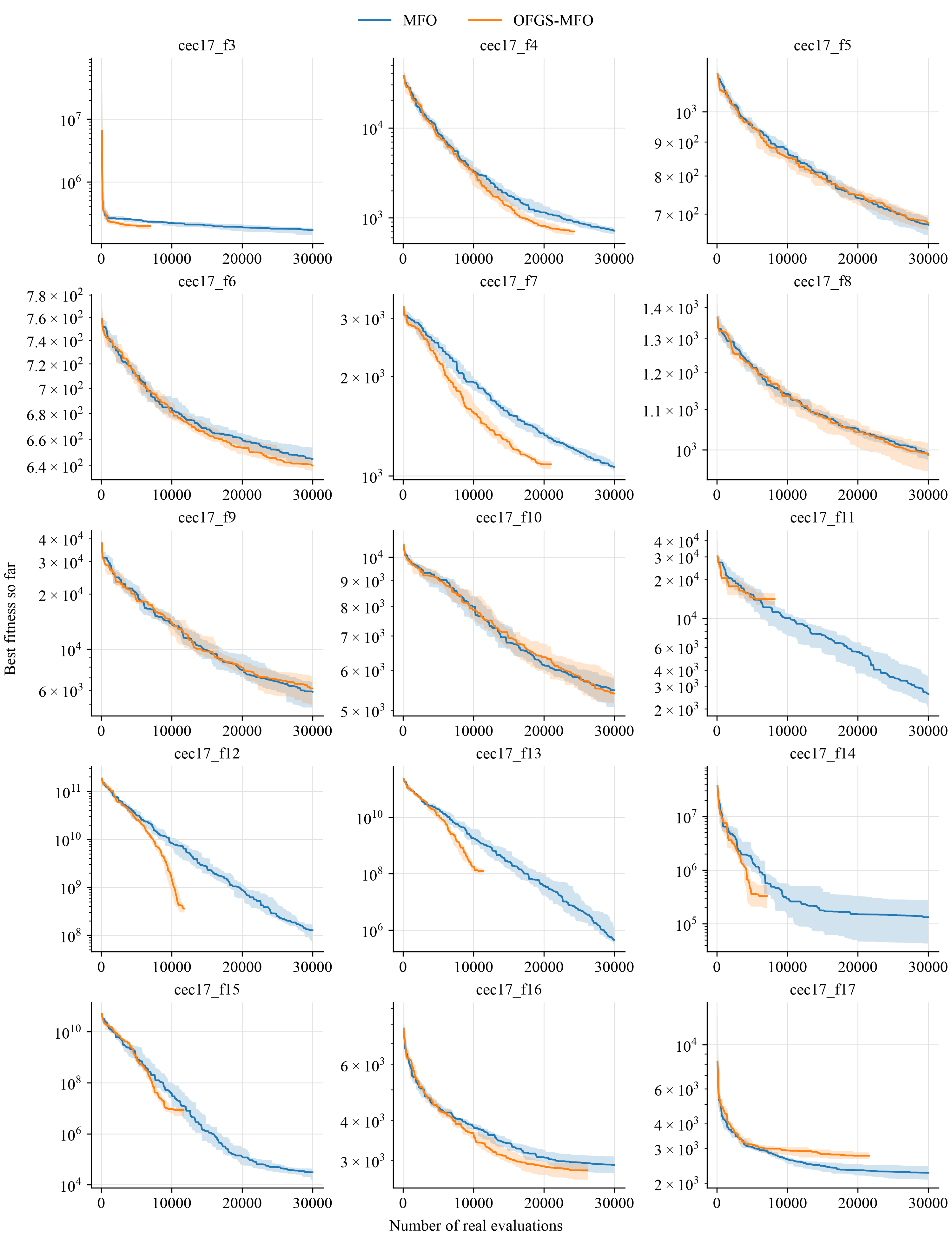}
\caption{Best fitness so far versus the number of real evaluations for MFO and OFGS-MFO on CEC2017 F3--F17 ($D = 30$, 20 independent runs). Lines show the median and shaded areas the 25--75\,\% range over the runs; a run that ends early keeps its final value.}
\label{fig:supp_so_fitness_2}
\end{figure}

\begin{figure}[H]
\centering
\includegraphics[width=0.9\linewidth]{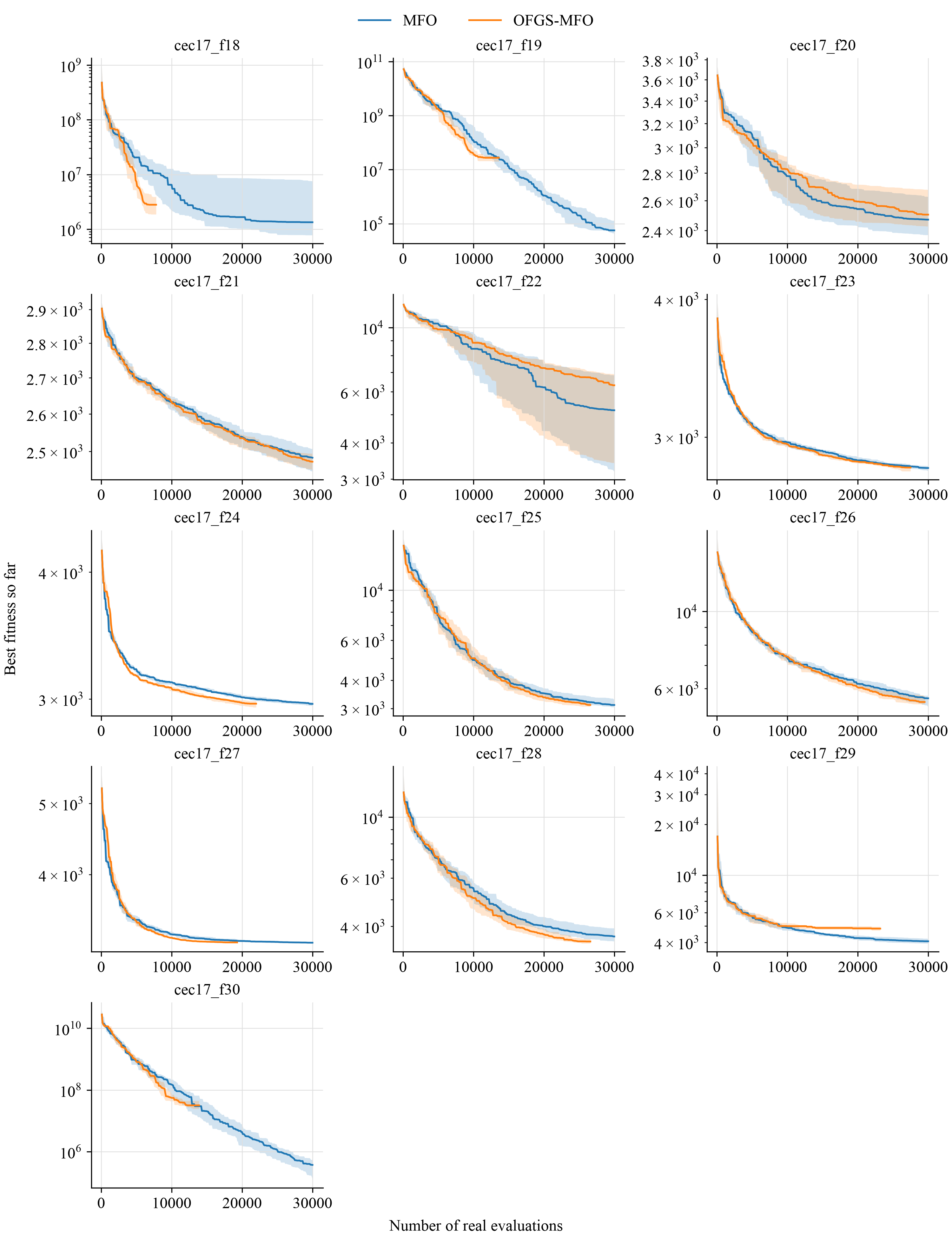}
\caption{Best fitness so far versus the number of real evaluations for MFO and OFGS-MFO on CEC2017 F18--F30 ($D = 30$, 20 independent runs). Lines show the median and shaded areas the 25--75\,\% range over the runs; a run that ends early keeps its final value.}
\label{fig:supp_so_fitness_3}
\end{figure}

\begin{figure}[H]
\centering
\includegraphics[width=0.9\linewidth]{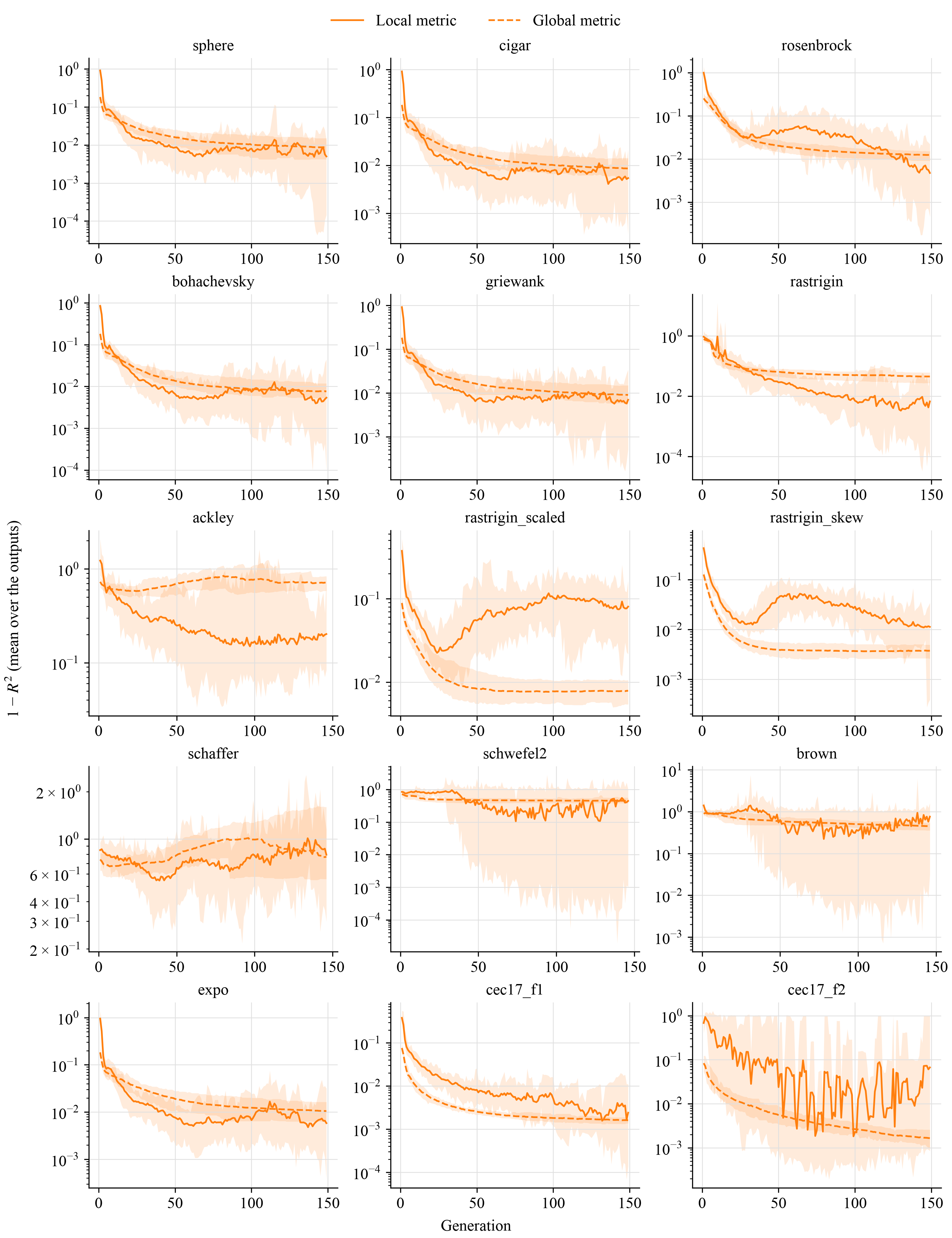}
\caption{Local and global error metrics ($1-R^2$) of the OFGS-MFO surrogate model versus generation on the 13 classical functions and CEC2017 F1--F2 (20 independent runs). Lines show the mean and shaded areas the minimum--maximum range over the runs.}
\label{fig:supp_so_error_1}
\end{figure}

\begin{figure}[H]
\centering
\includegraphics[width=0.9\linewidth]{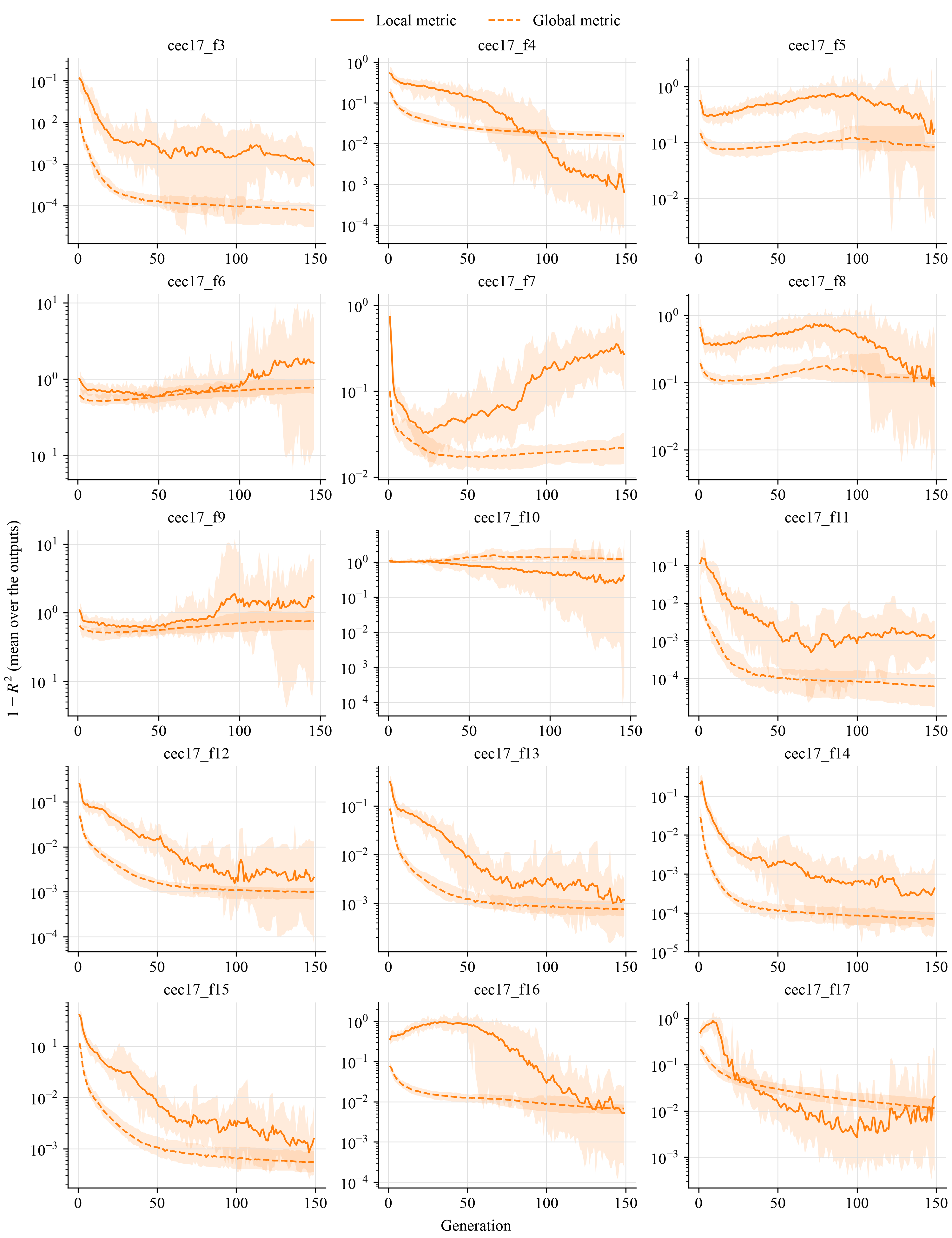}
\caption{Local and global error metrics ($1-R^2$) of the OFGS-MFO surrogate model versus generation on CEC2017 F3--F17 (20 independent runs). Lines show the mean and shaded areas the minimum--maximum range over the runs.}
\label{fig:supp_so_error_2}
\end{figure}

\begin{figure}[H]
\centering
\includegraphics[width=0.9\linewidth]{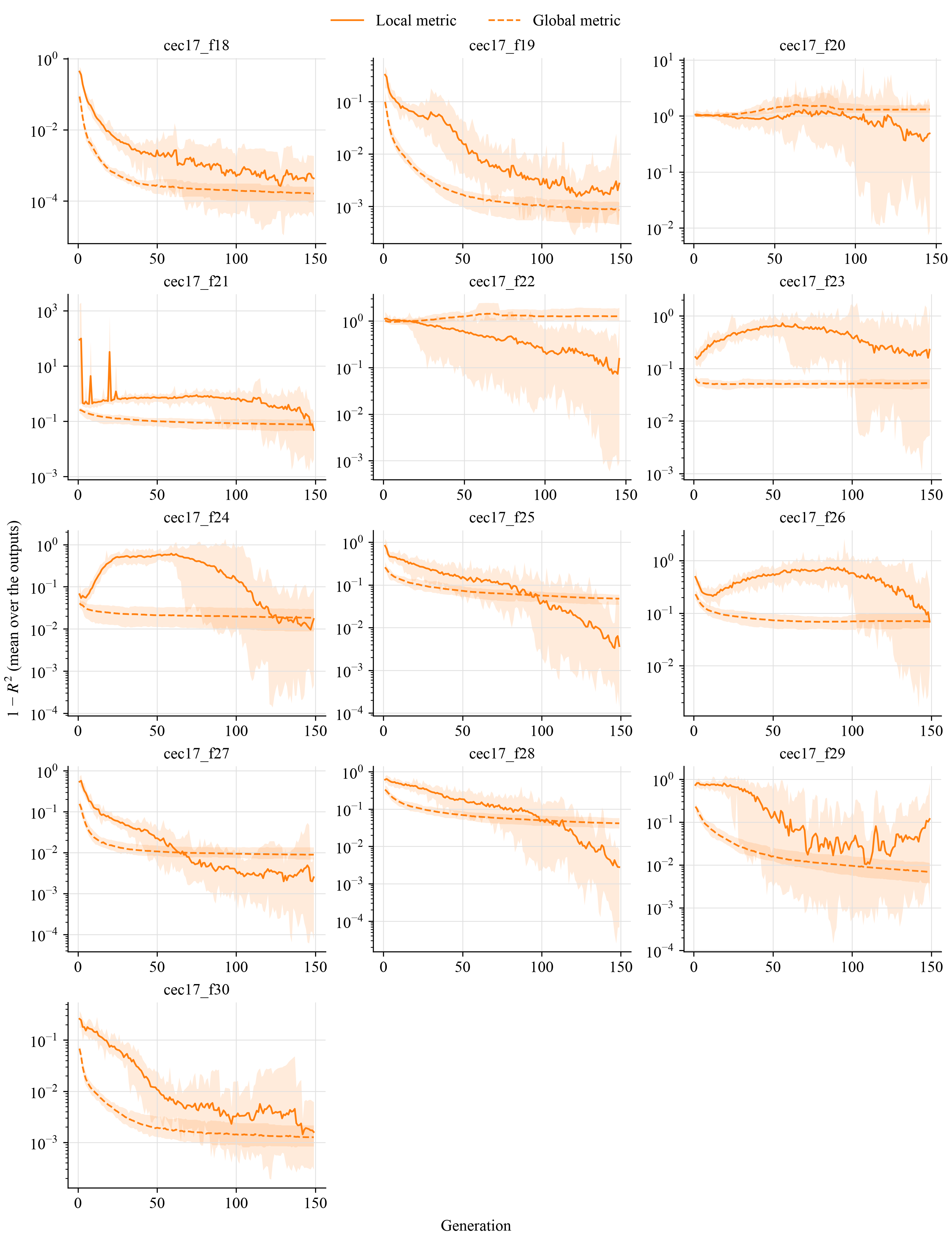}
\caption{Local and global error metrics ($1-R^2$) of the OFGS-MFO surrogate model versus generation on CEC2017 F18--F30 (20 independent runs). Lines show the mean and shaded areas the minimum--maximum range over the runs.}
\label{fig:supp_so_error_3}
\end{figure}

\begin{figure}[H]
\centering
\includegraphics[width=0.9\linewidth]{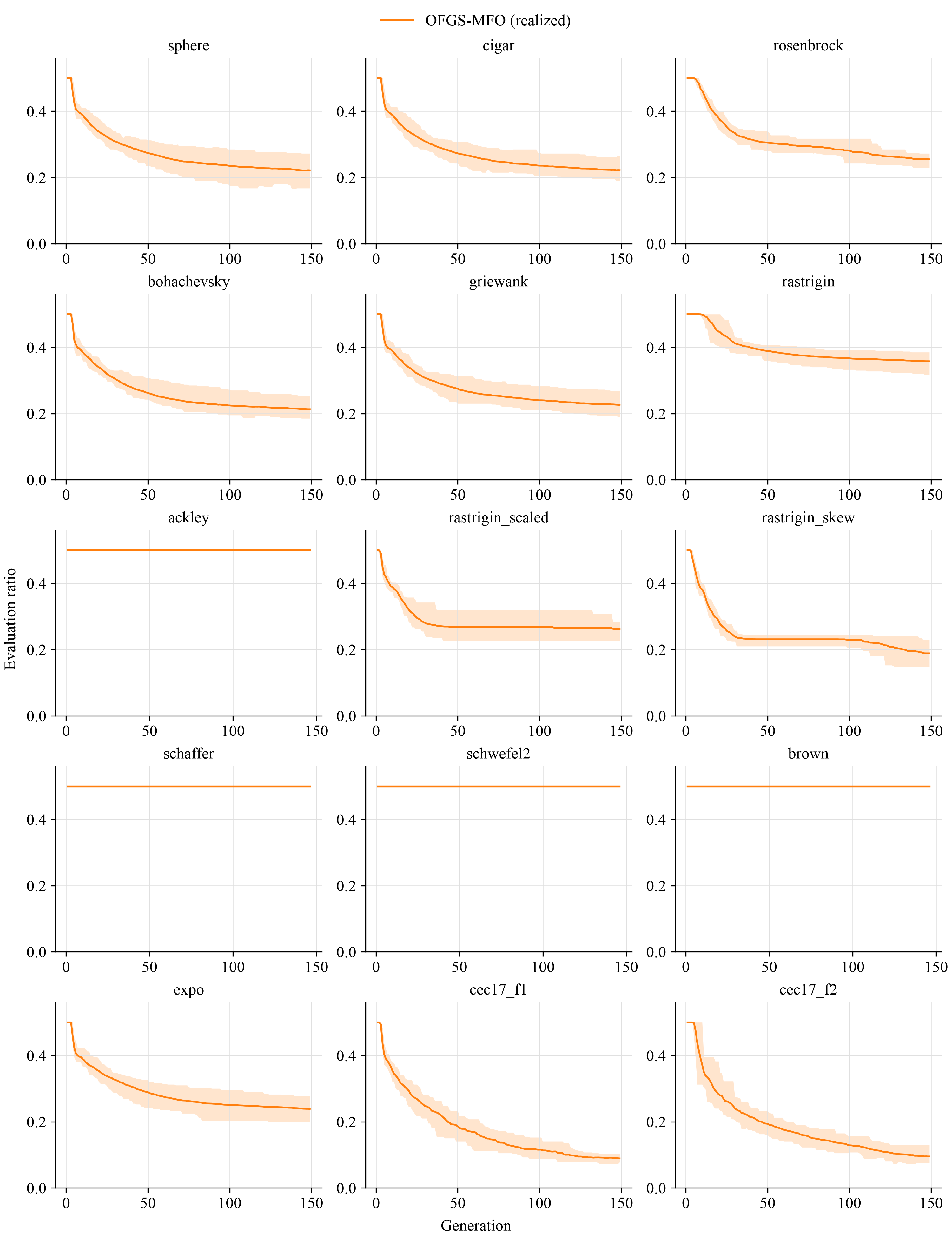}
\caption{Realized evaluation ratio of OFGS-MFO (real evaluations of a generation divided by the population size) versus generation on the 13 classical functions and CEC2017 F1--F2 (20 independent runs). Lines show the mean and shaded areas the minimum--maximum range over the runs.}
\label{fig:supp_so_ratio_1}
\end{figure}

\begin{figure}[H]
\centering
\includegraphics[width=0.9\linewidth]{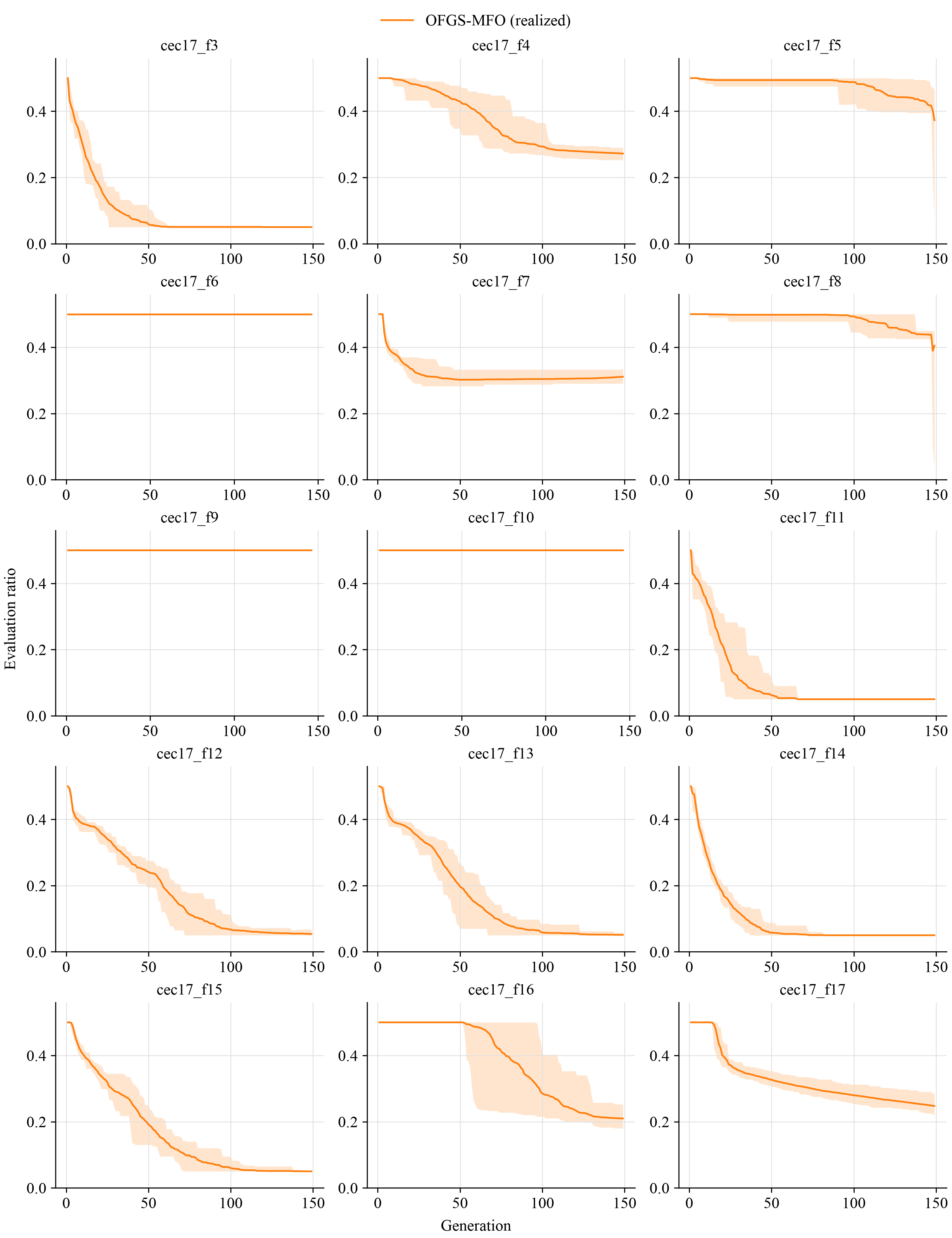}
\caption{Realized evaluation ratio of OFGS-MFO (real evaluations of a generation divided by the population size) versus generation on CEC2017 F3--F17 (20 independent runs). Lines show the mean and shaded areas the minimum--maximum range over the runs.}
\label{fig:supp_so_ratio_2}
\end{figure}

\begin{figure}[H]
\centering
\includegraphics[width=0.9\linewidth]{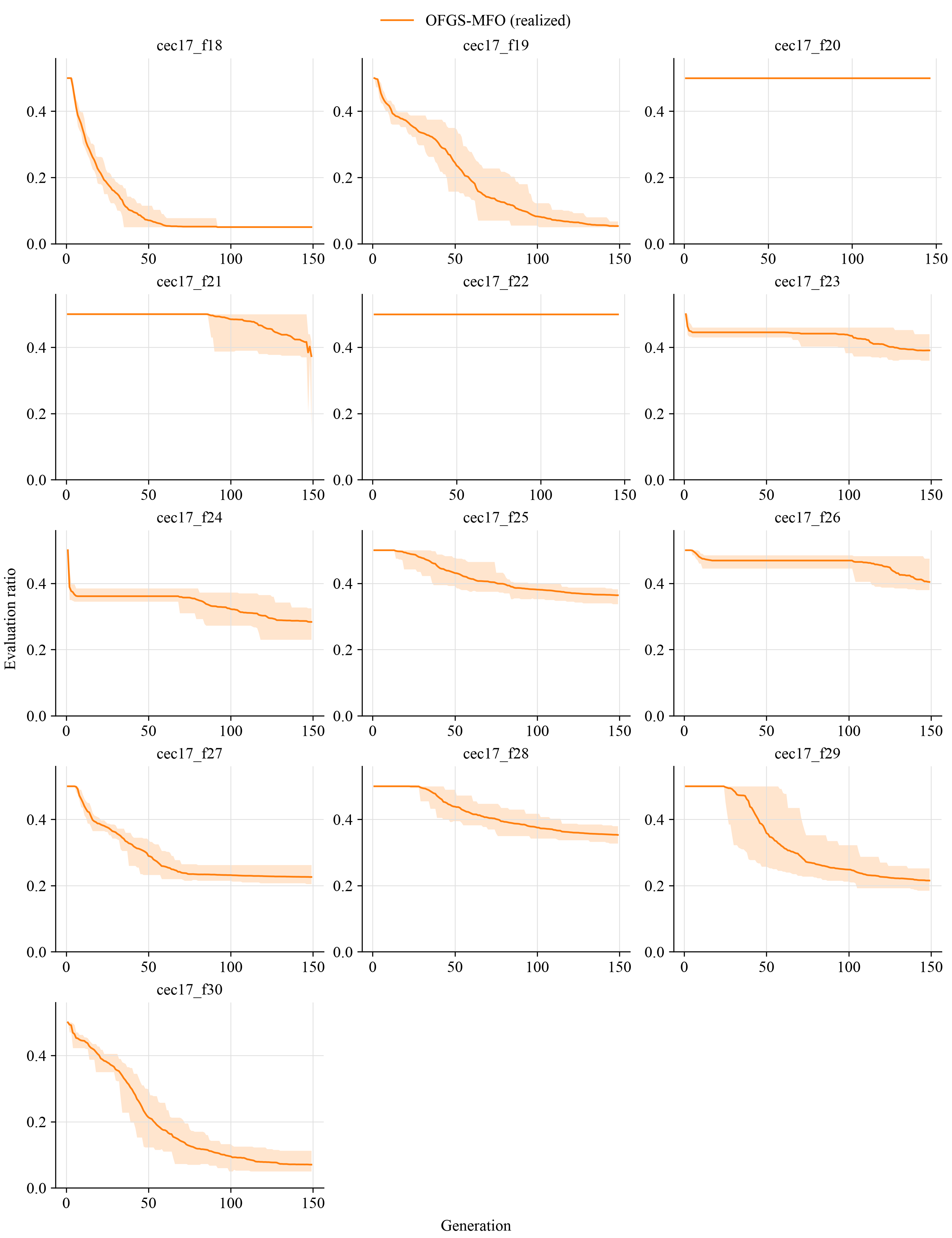}
\caption{Realized evaluation ratio of OFGS-MFO (real evaluations of a generation divided by the population size) versus generation on CEC2017 F18--F30 (20 independent runs). Lines show the mean and shaded areas the minimum--maximum range over the runs.}
\label{fig:supp_so_ratio_3}
\end{figure}

\section{Multi-Objective Benchmark Results}
\label{sec:supp_mo}

The following figures show the performance of OFGS in multi-objective benchmark problems.

\begin{figure}[H]
\centering
\includegraphics[width=0.9\linewidth]{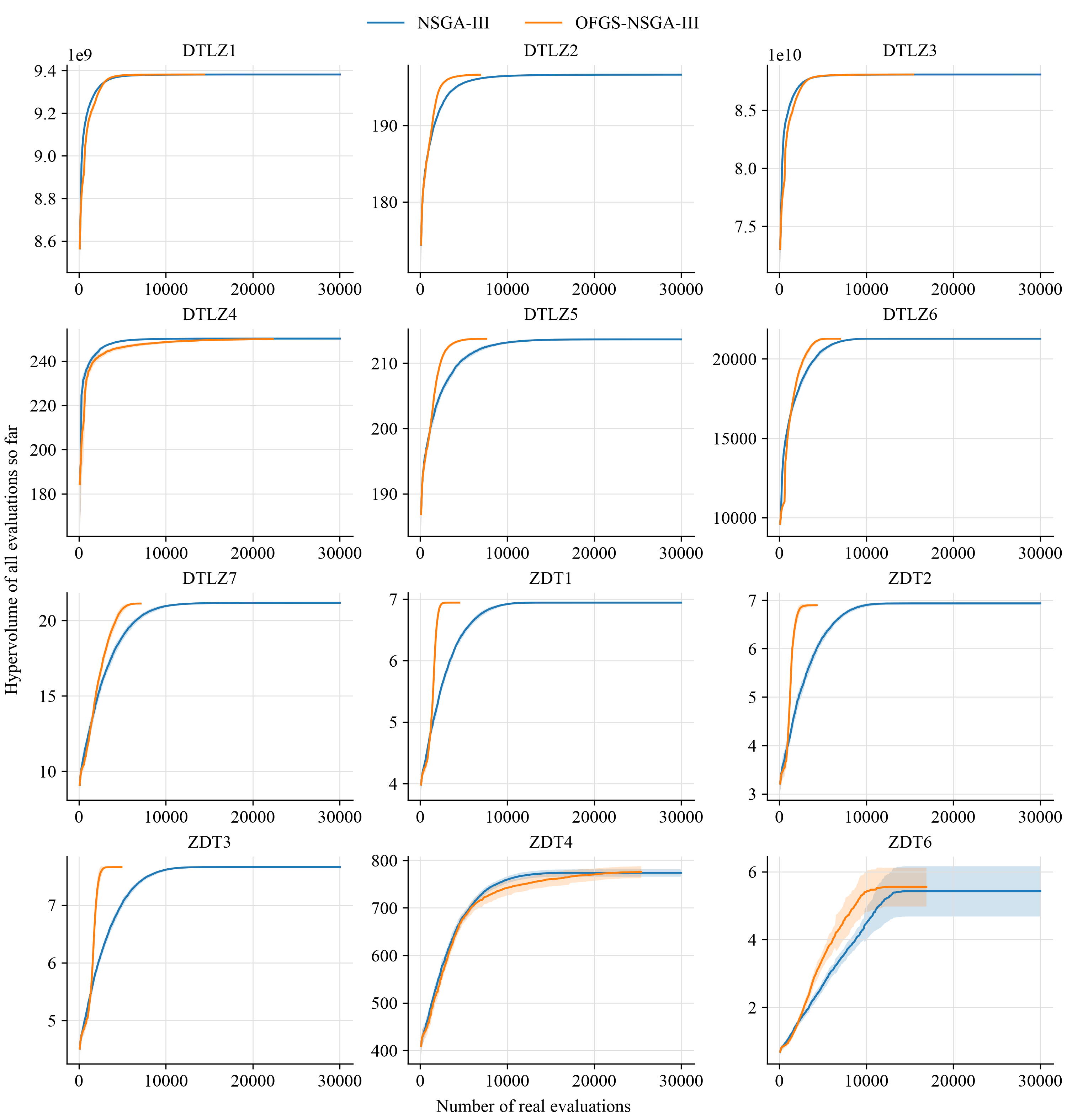}
\caption{Hypervolume of all real evaluations so far versus the number of real evaluations for NSGA-III and OFGS-NSGA-III on DTLZ1--DTLZ7 and ZDT1--ZDT4, ZDT6 ($D = 30$, 20 independent runs). Lines show the mean and shaded areas $\pm 1$ standard deviation over the runs; a run that ends early keeps its final value.}
\label{fig:supp_mo_hv}
\end{figure}

\begin{figure}[H]
\centering
\includegraphics[width=0.9\linewidth]{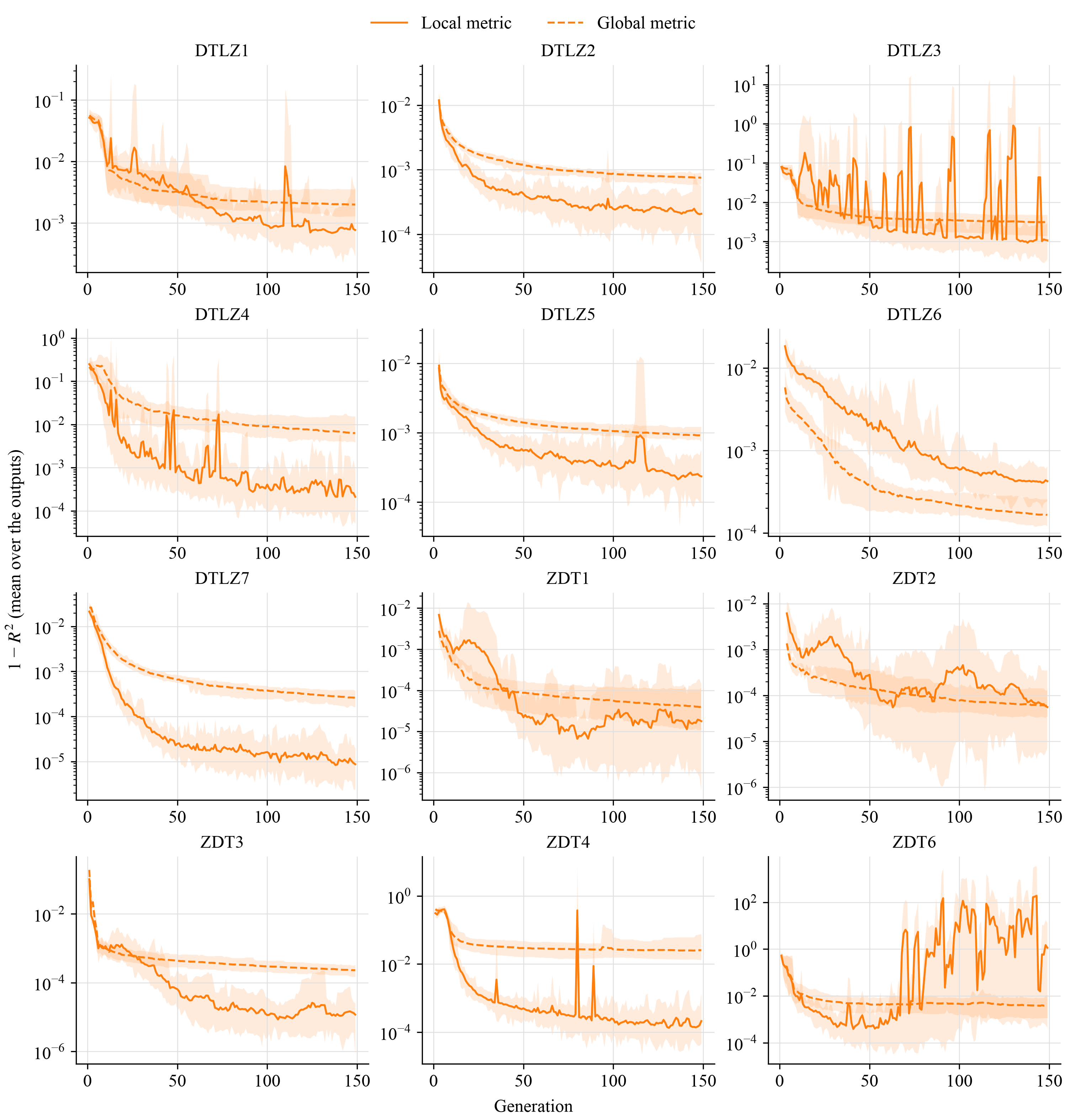}
\caption{Local and global error metrics ($1-R^2$, averaged over the objectives) of the OFGS-NSGA-III surrogate model versus generation on DTLZ1--DTLZ7 and ZDT1--ZDT4, ZDT6 (20 independent runs). Lines show the mean and shaded areas the minimum--maximum range over the runs.}
\label{fig:supp_mo_error}
\end{figure}

\begin{figure}[H]
\centering
\includegraphics[width=0.9\linewidth]{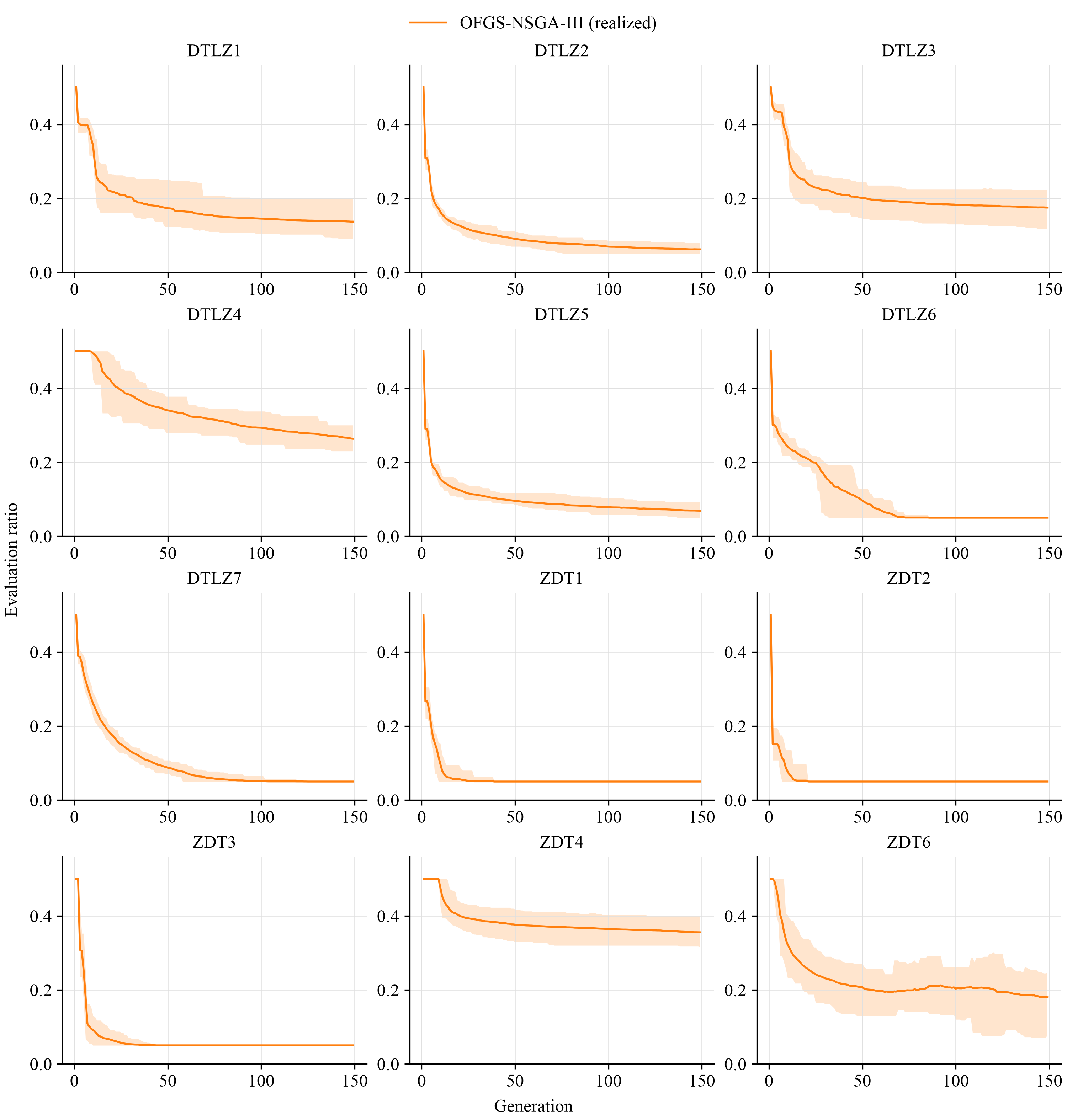}
\caption{Realized evaluation ratio of OFGS-NSGA-III (real evaluations of a generation divided by the population size) versus generation on DTLZ1--DTLZ7 and ZDT1--ZDT4, ZDT6 (20 independent runs). Lines show the mean and shaded areas the minimum--maximum range over the runs.}
\label{fig:supp_mo_ratio}
\end{figure}

\end{document}